\documentclass{article}
\usepackage[a4paper, margin=1in]{geometry}
\usepackage{graphicx}
\usepackage{subfiles} 
\usepackage{hyperref}
\usepackage{subcaption}
\usepackage{float}
\usepackage{amsmath}
\usepackage{listingsutf8}
\usepackage{listings}
\usepackage{comment}
\usepackage{authblk}
\usepackage{booktabs}
\usepackage{multirow}
\usepackage[table]{xcolor}
\usepackage{lineno}
\usepackage[numbers,sort&compress]{natbib}
\usepackage{tabularx}
\usepackage{array}

\newcommand{\deemph}[1]{\textcolor{gray}{#1}}

\lstdefinelanguage{json}{basicstyle=\ttfamily\footnotesize, breaklines=true, frame=single, numbers=left, numberstyle=\tiny, xleftmargin=2em, framexleftmargin=1.5em}
\title{Language-driven quantification of tumor-infiltrating lymphocytes in breast cancer whole-slide images}

\date{}
\author[1*]{Michelle Stegeman}
\author[1]{Frédérique Meeuwsen}
\author[2]{Enrico Munari}
\author[3]{Giuseppe Bogina}
\author[4,5]{Mieke van Bockstal}
\author[6]{Esther H. Lips}
\author[1]{Jeroen van der Laak} 
\author[1]{Francesco Ciompi}

\affil[1]{Department of Pathology, Radboud University Medical Center, Nijmegen, The Netherlands}
\affil[2]{Department of Pathology and Diagnostics, University and Hospital Trust of Verona, Verona, Italy}
\affil[3]{PathologyUnit, IRCCS Sacro Cuore Don Calabria Hospital, Negrar di Valpolicella (VR), Italy}
\affil[4]{Department of Pathology, Cliniques Universitaires Saint-Luc, Brussels, Belgium}
\affil[5]{Pôle MORF, Institut de Recherche Expérimentale et Clinique (IREC), Université catholique de Louvain, Brussels, Belgium}
\affil[6]{The Netherlands Cancer Institute, Amsterdam, The Netherlands}
\affil[*]{Corresponding author: \href{mailto:michelle.stegeman@radboudumc.nl}{michelle.stegeman@radboudumc.nl}}

\begin{document}
\maketitle

\noindent\textbf{Abstract}\par\noindent
Vision-language models enable image analysis through natural language prompts.
Here, we developed a framework that converts digital pathology image--text similarity from a pretrained vision-language model into a continuous biomarker score using a small annotated development dataset to select natural language prompts and similarity thresholds, without fine-tuning the model or training a downstream predictor.
We evaluated the framework using tumor-infiltrating lymphocyte (TIL) quantification in breast cancer across 1,140 whole-slide images from triple-negative breast cancer (TNBC) and human epidermal growth factor receptor 2 (HER2)-positive breast cancer, including 82 images with pathologist-assigned visual TIL scores for framework configuration and 1,058 images from external cohorts for validation.
Prompt-derived TIL scores showed performance within the range of three previously reported supervised TIL quantification methods and moderate to strong correlations with pathologist visual TIL scores (Spearman \(\rho = 0.70-0.75\)). 
Associations with pathological complete response after neoadjuvant therapy were cohort- and subtype-dependent, with associations observed in both TNBC and HER2-positive biopsy cohorts.
In 569 TNBC surgical resections, median-dichotomized prompt-derived scores stratified groups with significantly different overall survival \((\mathrm{log-rank}~p = 0.012)\). 
These findings demonstrate that pretrained vision-language representations can support quantitative TIL assessment and provide a framework that could be explored for other quantitative biomarkers.


\section{Introduction}
Biomarkers play an important role in clinical practice by supporting diagnosis, prognosis, treatment selection, and disease monitoring. In histopathology, subtle differences in cell morphology and tissue structure can contain crucial clinically relevant information that is assessed visually by a pathologist. Quantification of those features can be labor-intensive and subject to inter- and intra-observer variability \cite{VanBockstal2021ivita, VanBockstal2021a, Kazemi2023TSRTILs, Denkert2016}. Their clinical utility therefore depends on both their biological and clinical associations, and on the ability to measure them accurately, reproducibly, and consistently across observers. To improve the consistency, standardized assessment guidelines and computational approaches have been developed for more objective quantification.

A relevant example is the assessment of tumor-infiltrating lymphocytes (TILs) in breast cancer, which have gained significant attention in recent years, but reproducible assessment remains challenging \cite{Kos2020, Kilmartin2021IntraTumour, Cserni2023ONEST}. TILs reflect the host immune response against tumors and have been associated with prognosis and response to therapy \cite{He2020, Gao2020}. Their relevance is particularly well established for patients with early-stage triple-negative breast cancer (TNBC) and human epidermal growth
factor receptor 2 (HER2)-positive breast cancer. To standardize TIL assessment in breast cancer, the International Immuno-Oncology Biomarker Working Group on Breast Cancer (TILs WG) \cite{Salgado2015TILSwg} developed guidelines defining TILs as the proportion of the intratumoral stromal area occupied by mononuclear inflammatory cells.

Several computational approaches for automated TIL assessment on digital whole-slide images (WSIs) have been developed and evaluated \cite{Amgad2020, baharun2024automated, TILS_pitfalls}. While some methods directly predict slide-level TIL scores \cite{schirris2021weakstil, Schirris2025ECTIL}, many follow the visual TIL assessment guidelines by first segmenting tumor and stromal regions, followed by detecting lymphocytes \cite{Choi2023, Rasic_Stovgaard_Jylling_Salgado_Hartman_Rantalainen, Saltz2018, Le2020, Vater2026QuTILs, Fassler2022TILs}. These approaches have demonstrated promising performance, but they typically rely on supervised, task-specific deep learning techniques and therefore require a large amount of annotated training data, making model development  and adaptation to new tasks resource-intensive.

Recent advances in computer science have shifted focus from task-specific models towards foundation models. Rather than being optimized for a specific task, these models are pretrained on large-scale datasets, often using self-supervision, to learn representations that can be transferred across a variety of downstream tasks with minimal to no supervision. In computational pathology, histology foundation models \cite{wang2022CTransPath, Filiot2023phikon, kang2022benchmarking, chen2024uni, dippel2024rudolfv, hoptimus0, vorontsov2024virchow} have demonstrated impressive capabilities in generalizing across tissues, institutions, and downstream tasks, including few-shot and prototype-based classification, segmentation, and image retrieval. Among these, vision-language models (VLMs), including PLIP \cite{huang2023plip}, CONCH \cite{lu2024aconch}, PRISM \cite{shaikovski2024prism}, and BioMedCLIP \cite{zhang2024biomedclip}, have further developed these capabilities by jointly learning from paired image and text data. By pairing images with natural language concepts, VLMs enable language guided downstream tasks such as zero-shot classification, image--text retrieval, and image captioning.

Evaluations of vision and vision-language foundation models for biomarker assessment have primarily focused on classification tasks, such as predicting a binarized biomarker status from WSIs \cite{Neidlinger_benchmarking, Campanella2025SSLbenchmark, kaiko.ai2024eva}. For biomarkers that are assessed quantitatively on a continuous scale, such as TILs, categorical prediction does not address the challenge of measuring the biomarker itself. Recent work has shown that pathology vision foundation model features can also support continuous TIL assessment through label-efficient supervised regression \cite{Schirris2025ECTIL}, but this still requires training a biomarker-specific prediction model. Whether the image--text alignment learned by pathology VLMs can provide a quantitative signal from which a continuous biomarker can directly be derived without fine-tuning the VLM or training a task-specific downstream model remains an open research question.

\begin{figure}[ht]
    \centering
    \includegraphics[width=\textwidth]{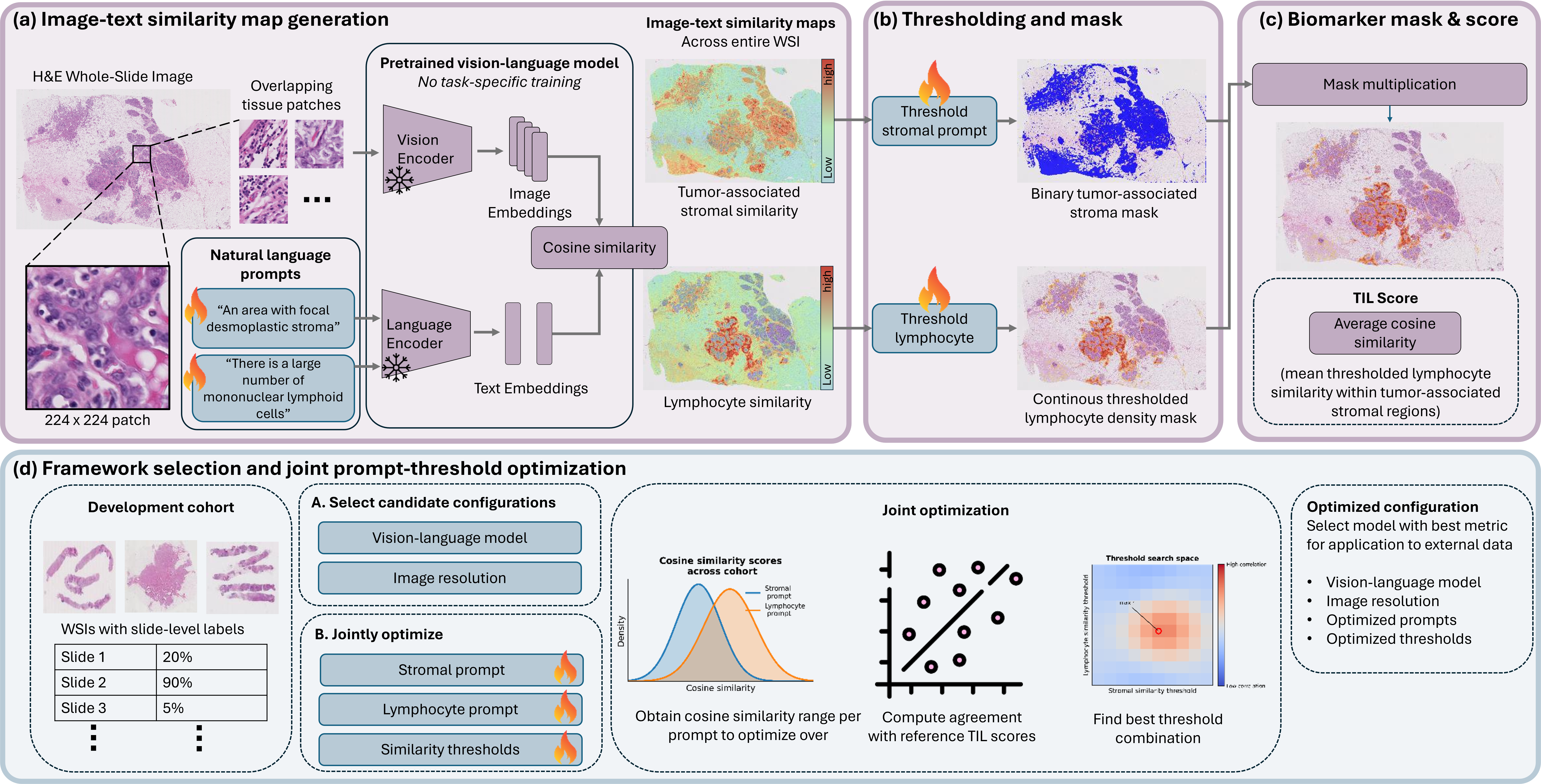}
    \caption{\textbf{Prompt-guided framework for estimating tumor-infiltrating lymphocytes in whole-slide images.} 
    (a) \textit{Image--text similarity map generation.} Whole-slide images are divided into overlapping tissue patches, which are encoded by the vision encoder of a pretrained vision-language model. Natural language prompts describing target tissues are encoded by the corresponding language encoder. Cosine similarity between image and text embeddings is computed for each tissue patch, generating a continuous prompt-specific similarity mask. 
    (b) \textit{Thresholding and mask generation.} The similarity maps are processed by applying a fixed threshold to obtain a binary tumor-associated stroma mask and a continuous lymphocyte density mask. The prompts and similarity thresholds are jointly optimized using slide-level reference labels.
    (c) \textit{TIL biomarker mask and slide-level score.} The two resulting masks are multiplied to obtain a single mask with a density measure within regions of interest for TIL scoring. A slide-level TIL score is calculated as the average cosine similarity.
    (d) \textit{Framework configuration selection and joint prompt–threshold optimization.} A development dataset with slide-level pathologist visual TIL scores is used to configure the framework. Candidate pretrained VLMs and image resolutions are evaluated and selected based on performance. The stromal and lymphocyte prompts and their corresponding similarity thresholds are jointly optimized. Agreement between prompt-derived and reference TIL scores is assessed using Pearson correlation. The best overall configuration, comprising the selected VLM and image resolution together with the optimized prompts and thresholds, is selected based on the average Pearson and Spearman correlation and finally applied to external WSIs.
    }
    \label{fig:framework_overview}
\end{figure}

Here, we introduce and evaluate a framework for quantitative biomarker assessment that derives continuous measurements directly from image--text similarity generated by publicly available pretrained VLMs (\autoref{fig:framework_overview}). The framework uses a small development dataset to select a fixed configuration, the VLM, natural language prompts, image resolution, and similarity thresholds, after which this configuration is applied unchanged to external datasets. We investigate this approach using TIL assessment in breast cancer as a use case, reproducing the key steps of the established visual TIL scoring workflow by combining natural language prompts for the localization of tumor-associated stroma with a continuous lymphocyte-related similarity signal. We select a single configuration using the development dataset and evaluate it without further adjustment across independent datasets by comparison with pathologist visual TIL assessment, three previously reported supervised methods, and clinical outcomes. Finally, we investigate whether the underlying image--text similarity  contains signals corresponding to the histological concepts described by the prompts.

\section{Methods}
\subsection{Materials}

In this section, we report the details of the datasets used in this study, including their tissue type, origin, available annotations and their use in the development and validation of our method.

\subsubsection{TIGER WSITILS development dataset}
We included the publicly available TIGER WSITILS training dataset \cite{tiger_data_description_webpage} released as part of the TIGER challenge \cite{rijthoven_tiger_2026} and used it without additional preprocessing or modifications.
This contains 82 WSIs (22 surgical resections and 60 biopsies) from patients with TNBC or HER2-positive breast cancer from Radboud University Medical Center (Radboudumc) (Nijmegen, the Netherlands) and the Jules Bordet Institute (Belgium), including slide-level visual TIL scores assigned by board-certified breast pathologists, following the recommendation of the TILs WG \cite{Salgado2015TILSwg}.  
We used this dataset as a \emph{development} set, exclusively for framework configuration, including selection of the vision-language model, image resolution, natural language prompts, and similarity thresholds.

\subsubsection{External biopsy evaluation datasets}
Three independent biopsy datasets were used to evaluate the fixed prompt-derived TIL configuration against pathologist visual TIL assessment and pathological complete response (pCR) following neoadjuvant chemotherapy (NACT): the IRCCS Sacro Cuore Don Calabria Hospital (SCDC) dataset, the Cliniques Universitaires Saint-Luc (DIGITILS) dataset, and the Netherlands Cancer Institute (NKI) dataset. In all three datasets, pCR was based on the local histopathological assessment of the resection specimen after NACT and indicated the absence of invasive cancer in the breast and axillary lymph nodes. SCDC derived pCR from the PINDER scoring system \cite{Goorts2018} (PINDER=1i for breast and PINDER=1+2 for lymph nodes). NKI and DIGITILS used \(ypT0/is, ypN0\), allowing residual ductal carcinoma in situ (DCIS) in the absence of invasive disease. In DIGITILS, pCR was determined using the Residual Cancer Burden (RCB) scoring system \cite{Symmans2007_rcb}, with RCB-0 corresponding to \(ypT0/is, ypN0\).

\paragraph{SCDC biopsy dataset}
The dataset from the SCDC hospital (Verona, Italy) contained 56 hematoxylin and eosin (H\&E)-stained biopsies from patients with TNBC \((n=15)\) and HER2-positive breast cancer \((n=41)\). Each slide was assigned a slide-level TIL score on a 0--100\% scale by a board-certified pathologist. Stromal tumor-infiltrating lymphocytes (sTILs) were scored by one pathologist following the recommendations of the TILs WG.

\paragraph{DIGITILS biopsy dataset}
The dataset from the Cliniques Universitaires Saint-Luc (Brussels, Belgium) included 77 H\&E-stained biopsies from patients with TNBC \((n=34)\) or HER2-positive breast cancer \((n=43)\). The TNBC slides \cite{vanbockstal2020tnbc} were assessed by 40 pathologists in the IVITA study \cite{VanBockstal2021ivita}. The HER2-positive slides originated from a separate study \cite{vanbockstal2024her2} and were assessed by three pathologists. In both cohorts, sTILs were scored following the recommendations of the TILs WG, and the median score across pathologists was used as the reference.

\paragraph{NKI biopsy dataset}
The dataset from the NKI (Amsterdam, Netherlands) consisted of 218 H\&E-stained WSIs from routine diagnostic cases of patients with TNBC. sTILs were scored by two pathologists following the recommendations of the TILs WG.

\subsubsection{RUMC-SURV surgical resection dataset}
The RUMC-SURV dataset contained 707 surgical resections from Radboudumc (Nijmegen, the Netherlands), including TNBC \(n=569\) and HER2-positive cases \(n=138\). This dataset was used to evaluate the association between prompt-derived TIL scores and overall survival (OS). OS was defined as the time in months from the date of breast cancer diagnosis to death from any cause. The patients who were alive at last follow-up were right-censored at that date. The dataset, although coming from the same center, was independent of the TIGER WSITILS development dataset.

\subsubsection{Additional reference datasets}
\paragraph{TIGER WSIROIS stroma reference set}
To assess whether image--text similarity localized tumor-associated stroma, we used the TIGER WSIROIS training dataset \cite{tiger_training_data_wsirois}. A subset of 151 TNBC cases from The Cancer Genome Atlas (TCGA) with pixel-level annotations originating from the Breast Cancer Semantic Segmentation (BCSS) dataset \cite{bcss_dataset} were used. 

\paragraph{TILs WG reference-image set}
To assess whether lymphocyte-related image--text similarity reflected quantitative variation in TIL density, we used 81 reference image patches from the International Immuno-Oncology Biomarker Working Group on Breast Cancer \cite{international_tils_working_group}. The initiative provided these images as educational reference material of sTIL assessment. The reference images covered a range of sTIL scores from 1\% to 95\%. For each image, the reference sTIL score was used as the reference value without further modification.

\subsection{Prompt-derived biomarker quantification framework}
We developed a framework for deriving slide-level biomarkers from WSIs using image--text embeddings generated by pathology vision-language foundation models. To apply the framework to a new biomarker, the required inputs are: 1) a development dataset with slide-level reference labels for optimization of the framework configurations, 2) target concepts describing the tissue regions or cells relevant to the biomarker, and 3) candidate natural language prompts for each target concept. Each target concept represents a histological feature of interest and is associated with corresponding natural language prompts used to identify relevant regions within a WSI.

First, WSIs are converted into prompt-specific image--text similarity heatmaps (\autoref{fig:framework_overview}.a). These heatmaps are transformed into binary localization or continuous masks (\autoref{fig:framework_overview}.b). The resulting masks are aggregated to derive quantitative biomarkers (\autoref{fig:framework_overview}.c). To select a fixed framework configuration, the model, prompts and similarity thresholds are optimized using the development dataset (\autoref{fig:framework_overview}.d).

\paragraph{Pixel-level image--text similarity maps.}
To obtain pixel-level heatmaps representing image--text similarity, each WSI was partitioned into overlapping patches, denoted \( p_i \in P \), where \( P \) is the set of all patches. Only patches containing tissue were included. For each pixel \( x \), we define \( P_x \subset P \) as the set of patches that include pixel \( x \). The cosine similarity between an image patch \( p_i \) and a textual prompt \( t \) is denoted by \( \text{CS}(p_i, t) \). The pixel-level similarity is obtained by averaging similarity scores of all patches containing that pixel.

\begin{equation}
CS(x,t) = \frac{1}{|P_x|} \sum_{p_i \in P_x} \text{CS}(p_i, t)
\label{eq:pixel_similarity}
\end{equation}

As defined in \autoref{eq:pixel_similarity}, for each textual prompt \( t \), the resulting similarity map assigns a continuous image--text cosine similarity score to each pixel  \( x \), based on the average similarity across overlapping tissue-containing patches covering that pixel.

\paragraph{Prompt-based binary localization.}
For target concepts that define a region of interest, the continuous similarity map was converted into a binary localization mask using a predefined threshold. This threshold was selected during joint optimization on the development dataset as described in \autoref{sec:optimization}. The binary localization mask (\( \text{M\_t} \)) for a target prompt \( t \) was generated using threshold \( \theta_s \), with each pixel \( x \) classified as

\begin{equation}
M_t(x) = \begin{cases} 1 & \text{if } \text{CS}(x,t) \geq \theta_s \\ 0 & \text{otherwise} \end{cases}
\label{eq:binary_mask}
\end{equation}
 
As defined in \autoref{eq:binary_mask}, (\( \text{M\_t} \)) = 1 indicates relevance to the target concept, whereas (\( \text{M\_t} \)) = 0 indicates non-relevant regions.

\paragraph{Prompt-based continuous quantification.}
For target concepts represented as continuous measures or density-like signals, low similarity values from the image--text similarity map were filtered by threshold \( \theta_l \) and set to 0. The threshold was applied to suppress regions with a wide variety of low similarity values while maintaining the relative differences in similarity among the rest of the regions. The continuous mask \(\text{D}_t(x) \) for target prompt \( t \) was generated by applying threshold \( \theta_l \).

\begin{equation}
D_t (x) = \begin{cases} 0 & \text{if } \text{CS}(x,t) < \theta_l \\ \text{CS}(x,t) & \text{otherwise} \end{cases}
\label{eq:continous_mask}
\end{equation}

where \(\text{D}_t(x) \) represents the thresholded prompt similarity at pixel \( x \) and serves as a continuous proxy for the density of the target concept.

\paragraph{Slide-level biomarker quantification.}
Two masks can be combined through element-wise operations, including multiplication, addition, or subtraction, to obtain a single mask relevant for assessing the biomarker. The resulting mask was used for slide-level biomarker quantification.

\paragraph{Configuration optimization.}
\label{sec:optimization}
The prompts and thresholds were jointly optimized using the slide-level reference labels from the development dataset. This strategy selects the configuration with the strongest correlation with the reference values, without requiring independent optimization of each component or pixel-level annotations of the target concept.

For each target concept, we defined a structured prompt space to identify two main components: 1) sentence formulations and 2) target-concept descriptions. The target concepts and corresponding sentence formulations were curated by a board-certified pathologist to capture semantic variability in histological descriptions. Candidate prompts were generated by inserting each target concept-specific description into the sentence templates by replacing the placeholder ``CLASSNAME''.

\subsection{Application to TIL quantification}
We applied the framework to TIL quantification in breast cancer. Following the workflow recommended by the TILs WG, the TILs are assessed as the average lymphocyte prompt cosine similarity within tumor-associated stromal regions. We therefore used two target concepts: 1) tumor-associated stroma (STR) and 2) lymphocytes (LYM). The tumor-associated stroma mask was represented as a binary localization mask, and lymphocytes were represented by a continuous similarity mask. The two masks were multiplied to restrict the lymphocyte signal to regions classified as tumor-associated stroma. The slide-level score was calculated as the average cosine similarity within tumor-associated stromal regions as defined in \autoref{eq:TIL_score}. Here \(X_s\) denotes the pixels classified as tumor-associated stroma, and \(D_t(x)\) denotes the thresholded lymphocyte mask at location pixel \(x\).

\begin{equation}
TIL score = \frac{1}{|X_s|} \sum_{x \in X_s} D_t(x)
\label{eq:TIL_score}
\end{equation}

Within each model--resolution configuration, prompt and threshold combinations were selected by maximizing Pearson correlation between prompt-derived and visual TIL score. Pearson correlation was used as the objective because the prompt-based TIL score is intended to provide a quantitative estimate of TIL density. The final model--resolution configuration was selected using the mean of Pearson and Spearman correlations.

Prompt and threshold optimization was performed jointly for the tumor-associated stroma (STR) and lymphocytes (LYM) target concepts, using the target concept descriptions and sentence templates described in Supplementary listing S1. For each prompt, ten evenly spaced threshold values were sampled between the 2.5th and 97.5th percentiles of the dataset-wide cosine-similarity distribution. An exhaustive grid search identified the threshold pair that maximized associations with visual TIL reference scores.

\subsubsection{Vision-language foundation models}
We considered several publicly available pathology vision-language foundation models for the analysis, as summarized together with their inclusion and exclusion criteria in Table S1. The two publicly available pathology-specific VLMs, PLIP and CONCH, were selected for the framework evaluation. They provide aligned image and text representations at the patch level, enabling direct computation of patch-level image--text similarity. For both models, images were resized to 224 $\times$ 224 pixels and encoded into 512-dimensional image embeddings. The corresponding text encoders produced embeddings in the same aligned feature space, and image--text similarity was computed using cosine similarity.

PRISM was not included in the framework evaluation because its image and text representations are aligned at the slide level, whereas our framework relies on patch-level image--text similarity. However, PRISM was included in a separate exploratory evaluation of lymphocyte-related image--text similarity using reference image patches, alongside PLIP and CONCH.

\subsubsection{Tumor-associated stroma classification}
To assess whether image--text cosine similarity can identify the stromal region relevant to TIL quantification, we evaluated its performance in classifying tumor-associated stroma using densely annotated patches from the \textit{TIGER WSIROIS stroma reference set}. The annotations contained seven tissue classes that were broader than the tumor-associated stroma class and were therefore merged into a rest category. WSIs were divided into non-overlapping patches of $224 \times 224$ pixels at each of the four evaluated resolutions: 0.5, 1.0, 2.0, and 4.0 \textmu m/px. For each patch, the proportion of pixels annotated as stroma was calculated from the corresponding pixel-level annotation mask. Patch counts and tissue coverage statistics for each class and resolution are reported in Table S3. A patch was assigned a positive label when its annotated proportion of stromal tissue exceeded a coverage threshold, with thresholds ranging from 10\% to 100\%. 

For each model, image resolution, and stromal tissue-coverage threshold, patches were balanced by random downsampling of the majority class. Patch-level classification performance was evaluated using stratified five-fold cross-validation. For each candidate stromal prompt, AUC was calculated independently on each held-out fold and averaged across the five folds. The prompt with the highest mean cross-validation AUC was used to summarize performance for each model--resolution combination.

\subsubsection{Quantitative TIL assessment}
To assess whether the models' image--text cosine similarity reflects variation in lymphocyte density, we correlated cosine similarity to lymphocyte-related text prompts with established sTIL scores of the \textit{TILs WG reference-image set}. We expected that images with higher lymphocyte density would show higher cosine similarity to prompts describing greater lymphocyte abundance, such that a positive correlation between cosine similarity and reference TIL scores would indicate that the model captures a quantitative signal related to sTIL density. This is relevant for TIL quantification, which requires assessment of lymphocyte density within the tumor-associated stroma.

For each vision-language model, we evaluated 88 unique text prompts describing lymphocyte presence or abundance, including prompts such as \textit{"There is an abundance of Immune cells``} and \textit{"High numbers of Tumor-infiltrating lymphocytes are visible``} (Supplementary listing S1). For each image--prompt pair, we calculated the cosine similarity between the image and text embeddings generated by the model. To measure the prompt-based association with sTIL density, cosine similarity values were correlated with the reference sTIL scores across the 81 images.

\subsubsection{Supervised reference methods}
For comparison with the prompt-derived approach, we included three of the highest-performing supervised TIL quantification methods previously evaluated in the TIGER study \cite{rijthoven_tiger_2026}: \textit{biototem}\footnote{\url{https://github.com/biototem/TIGER_challenge_2022}}, \textit{cellsvision}\footnote{\url{https://github.com/XulinChen/Algorithm-for-Tiger-Challenge}}, and \textit{didsr}\footnote{\url{https://github.com/DIDSR/DIDSR-TiGER}}. All three methods are open-source, with implementations publicly available on GitHub. Implementations followed those used in the original study, and no further adaptations or task-specific optimization were performed.

\subsubsection{Statistics and reproducibility}
The development dataset contained 82 WSIs. 

Associations between prompt-derived and pathologist visual TIL scores were quantified using Pearson's correlation coefficient (\(r\)) and Spearman's rank correlation coefficient (\(\rho\)). The numbers of cases included were 218 WSIs from NKI, 77 from DIGITILS, and 56 from SCDC. 

For analyses of pCR, discrimination was quantified using the area under the receiver operating characteristic curve (AUC). Analyses were performed separately by cohort and molecular subtype and the numbers of cases included in each analysis were: SCDC TNBC \(n=15\), SCDC HER2-positive \(n=41\), DIGITILS TNBC \(n=34\), DIGITILS HER2-positive \(n=43\), and NKI TNBC \(n=218\). Confidence intervals (CIs) for AUCs were estimated using non-parametric bootstrap resampling with 1,000 resamples. For each bootstrap iteration, \(n\) observations were sampled with replacement from the original cohort, where \(n\) was the cohort sample size. Bootstrap samples containing only one pCR class were excluded. CIs were calculated using the 2.5th and 97.5th percentiles of the resulting bootstrap AUC distribution. Statistical significance was assessed using a one-sided permutation test with 2,000 permutations. For each permutation, the pCR labels were randomly permuted while the TIL scores were held fixed, and the AUC was recalculated. The permutation \(P\) value was defined as the proportion of permuted AUCs greater than or equal to the observed AUC. A fixed random seed was used for reproducibility of both bootstrap resampling and permutation testing. Statistical significance was defined as \(P<0.05\).

OS was evaluated on 707 cases and separately in TNBC \(n=569\) and HER2-positive \(n=138\) surgical resection cohorts. OS was defined as the time in months from breast cancer diagnosis to death from any cause, with patients alive at the last follow-up right-censored at that date. For each method, TIL scores were dichotomized at the cohort-specific median into high- and low-score groups. Survival distributions were estimated using Kaplan--Meier curves and compared using the log-rank test. Analyses were performed in Python (version 3.9.15) using the \texttt{KaplanMeierFitter} and  \texttt{logrank\_test} functions from the Python lifelines package (version 0.27.8).

\section{Results}
\subsection*{Selection of the prompt-derived TIL configuration}
We first established the prompt-derived TIL biomarker configuration using the TIGER WSITILS development dataset. This dataset was used exclusively for selection of the vision-language model, image resolution, stromal and lymphocyte prompts, and corresponding similarity thresholds. 

Candidate prompts (Supplementary listing S1) were constructed from concepts relevant to TIL assessment according to the TILs WG recommendations. Six stromal descriptions were combined with 11 sentence templates, resulting in 66 stromal prompts, and eight lymphocyte descriptions were combined with 11 templates, resulting in 88 lymphocyte prompts. Exhaustive evaluation of all stromal--lymphocyte prompt combinations resulted in 5,808 prompt pairs. CONCH and PLIP were evaluated across four image resolutions (Figure S1) and 100 threshold combinations for each prompt pair. Within each model--resolution setting, prompt and threshold combinations were optimized on the development dataset, and the configurations with the highest Pearson correlation between prompt-derived TIL score and pathologist visual TIL score are summarized in Table S2.

For external evaluation, the final model--resolution configuration was selected using the mean of the Pearson and Spearman correlations with visual TIL scores in the development dataset.  Based on this criterion, CONCH at 0.5 \textmu m/px was selected, with the stromal prompt ``\emph{An area with focal desmoplastic stroma}'' and the lymphocyte prompt ``\emph{There is a large number of mononuclear lymphoid cells}'', together with their corresponding similarity thresholds. This configuration achieved a Pearson correlation of 0.830 and a Spearman correlation of 0.847. 

Further evaluation of the prompt formulation showed that performance depended on both the sentence and concept formulation (Figures S2 and S3). Variation across lymphocyte descriptions was greater than that across stromal descriptions, indicating greater sensitivity to the terminology used for the lymphocytes. Prompts containing the term \textit{``mononuclear lymphoid cells''} generally resulted in the highest correlations on the development dataset. Stromal descriptions referring to \textit{``desmoplastic"} or \textit{``peritumoral stroma"} achieved higher performance than more generic descriptions such as \textit{``connective tissue"} or \textit{``stroma"}. 

Optimization revealed that both model architecture and image resolution strongly influenced biomarker performance, with CONCH consistently outperforming PLIP. The optimal configuration achieved a strong correlation with pathologist-derived TIL scores and was fixed for all external validation analyses.

Following configuration selection, the fixed prompt-derived TIL configuration was evaluated without further modification across independent evaluation datasets. With this configuration, we assessed: (1) its correlation with pathologist-assessed TIL scores on biopsies, (2) its association with response to NACT in biopsies, and (3) its ability to stratify survival outcomes in surgical resection specimens.

\subsection*{Prompt-derived TIL scores correlate with pathologist visual TIL assessment}
To evaluate generalization beyond the data used for configuration, we evaluated the correlation between prompt-derived and pathologist-assessed TIL scores across three independent datasets from different institutions and patient populations: NKI, DIGITILS, and SCDC. NKI included TNBC cases, whereas DIGITILS and SCDC included both TNBC and HER2-positive cases.

Across the three datasets, prompt-derived TIL scores showed a moderate to strong correlation with visual TIL assessment. Pearson correlations ranged from 0.66 to 0.80 and Spearman correlations from 0.70 to 0.75 (\autoref{tab:correlation_table}).

In the NKI dataset, containing TNBC cases only, the prompt-derived TIL score correlated with visual TIL assessment with Pearson \(r = 0.66\) and Spearman \(\rho=0.70\). On the DIGITILS dataset, containing HER2-positive and TNBC biopsies, the Pearson and Spearman correlations were \(r = 0.76\) and \(\rho = 0.75\), respectively. On the SCDC dataset, correlations of \(r = 0.80\) and \(\rho = 0.73\) showed a strong correlation with pathologist visual TIL scoring on HER2-positive and TNBC biopsies.

Across datasets, the moderate to strong correlation indicates that the fixed prompt-derived configuration maintained its association with visual TIL assessment when applied without further optimization to independent datasets. Comparison with supervised reference methods showed that the performance is within the range observed across the three reference methods, although relative performance varied between cohorts.

\begin{table}[t]
\caption{\textbf{Correlation of computational TIL scores with pathologist visual assessment.} Pearson (P) and Spearman (S) correlations are reported for each method across NKI, DIGITILS, and SCDC. Bold formatting denotes the best-performing method for each dataset and metric, underlining denotes the second-best method.}
\label{tab:correlation_table}
\centering
\begin{tabular}{lcccccc}
\toprule
Method &
\multicolumn{2}{c}{\textbf{NKI}} &
\multicolumn{2}{c}{\textbf{DIGITILS}} &
\multicolumn{2}{c}{\textbf{SCDC}} \\
\cmidrule(lr){2-3}
\cmidrule(lr){4-5}
\cmidrule(lr){6-7}
&
\textbf{P} & \textbf{S} &
\textbf{P} & \textbf{S} &
\textbf{P} & \textbf{S} \\
\midrule
\textit{our approach} & \textbf{0.66} & \textbf{0.70} & \underline{0.76} & \underline{0.75} & \underline{0.80} & \deemph{0.73} \\
biototem & \textbf{0.66} & \underline{0.67} & \deemph{0.64} & \underline{0.75} & \deemph{0.76} & \textbf{0.82} \\
cellsvision & \deemph{0.55} & \deemph{0.59} & \textbf{0.85} & \textbf{0.83} & \deemph{0.74} & \deemph{0.69} \\
didsr & \underline{0.64} & \deemph{0.64} & \deemph{0.65} & \deemph{0.72} & \textbf{0.87} & \underline{0.78} \\
\bottomrule
\end{tabular}
\end{table}

\begin{figure*}[t]
    \centering
    \includegraphics[width=\textwidth]{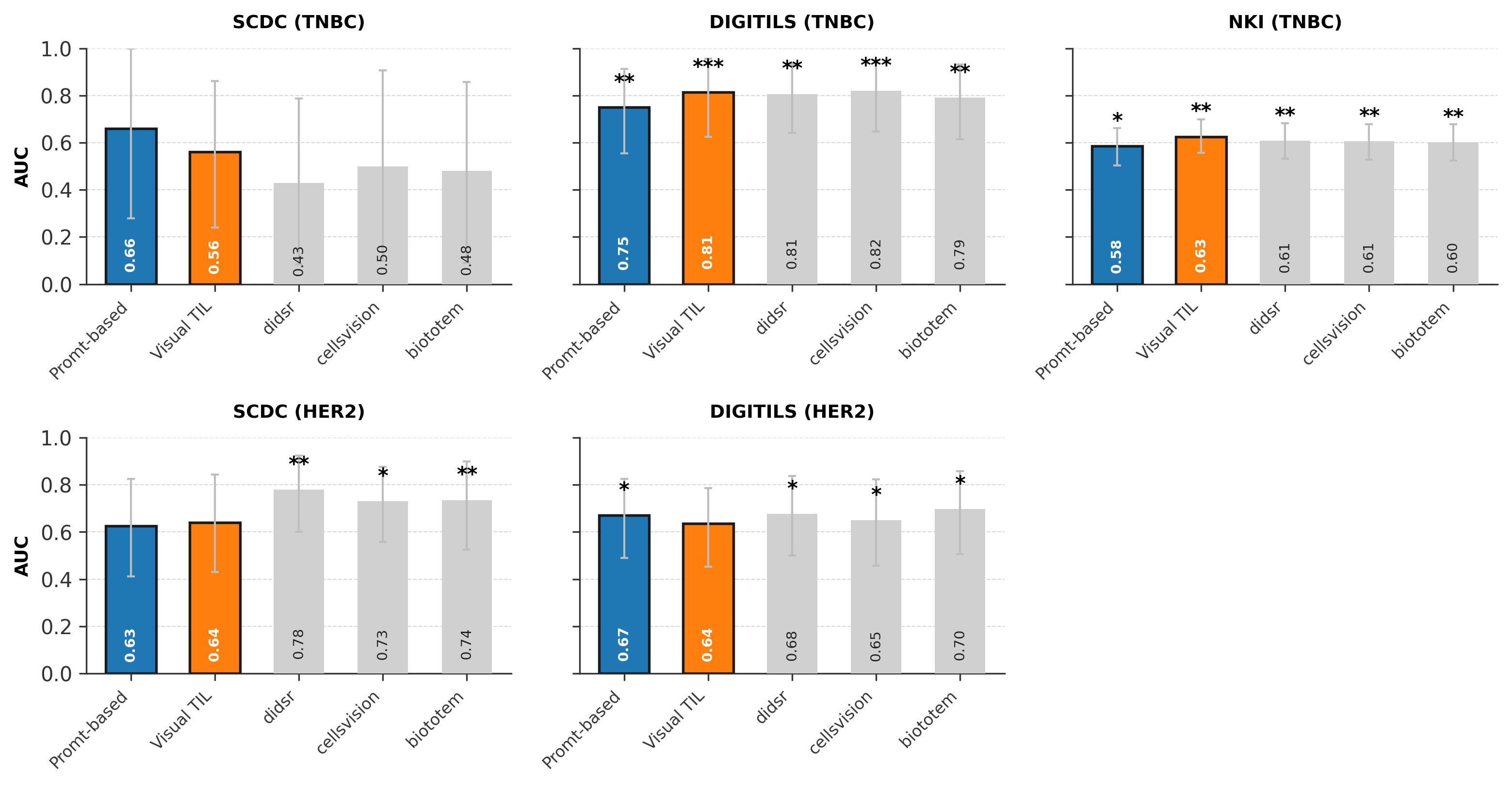}
    \caption{\textbf{Association between computational TIL scores and pathological complete response after neoadjuvant therapy.} Model performance for association with pathological complete response is shown for TNBC cohorts (top row) and HER2-positive breast cancer cohorts (bottom row). Bar heights indicate the AUC for each model, with numeric AUC values displayed at the base of each bar. Error bars represent the 95\% confidence intervals estimated by bootstrapping with 1,000 resamples. Statistical significance of each AUC was assessed using a one-sided permutation test with 2,000 permutations and is indicated via * p\textless0.05, ** p\textless0.01, *** p\textless0.001}
    \label{fig:auc_pcr_barplots}
\end{figure*}

\subsection*{Prompt-derived TIL scores associate with treatment response in biopsies}
We next evaluated whether prompt-derived TIL scores discriminated pCR following NACT across the available TNBC and HER2-positive breast cancer biopsy cohorts (\autoref{fig:auc_pcr_barplots}).

In the SCDC TNBC cohort, the prompt-derived score resulted in an AUC of 0.66, but this was associated with wide confidence intervals \((95\%~\mathrm{CI}~0.282\text{--}1.000)\) and the permutation test was not significant (\(p = 0.1515)\). This cohort contained only 15 TNBC cases. Visual TIL scoring as well as the supervised reference methods similarly showed wide confidence intervals and a pattern of near-random and non-significant discrimination.

In the larger NKI TNBC cohort, the prompt-derived TIL scores showed more modest discrimination \((\mathrm{AUC}~0.58, 95\%~\mathrm{CI}~0.504\text{--}0.661)\), although the association remained statistically significant \((p = 0.0145)\). In the DIGITILS TNBC cohort, prompt-derived TIL scores resulted in an AUC of 0.75 \((95\%~\mathrm{CI}~0.554\text{--}0.912)\), which was also statistically significant \((p = 0.0075)\). In both cohorts, visual TIL scores showed higher AUCs than the prompt-derived scores, with statistically significant discrimination for both approaches. The supervised reference methods also showed significant discrimination in both cohorts.

Similar heterogeneous associations were observed in the HER2-positive cohorts. In the SCDC HER2-positive cohort, prompt-derived TIL scores resulted in an AUC of 0.63 \((95\%~\mathrm{CI}~0.412\text{--}0.826,\; p = 0.1125)\), while visual TIL scoring resulted in a similar AUC of 0.64. The supervised reference methods resulted in numerically higher AUCs \((0.73\text{--}0.78)\) and showed statistically significant results. In the DIGITILS HER2-positive cohort, the prompt-based TIL score resulted in an AUC of 0.67 \((p = 0.0285)\), whereas visual TIL scoring resulted in an AUC of 0.64 and was not statistically significant. The supervised reference methods showed similar AUC scores (AUC range, 0.65–0.70), with statistically significant discrimination.

The discrimination of pCR using TIL scoring varied across cohorts and molecular subtypes. The prompt-derived and visual TIL scores showed cohort-dependent performance, with differences in AUC between the scores in both directions across cohorts and no consistent pattern favoring either score. Significant associations with pCR were observed for the prompt-derived score in several cohorts, as well as for visual TIL scoring and the supervised reference methods.

\subsection*{Prompt-derived TIL scores stratify survival in TNBC surgical resections}
We next evaluated overall survival stratification in the RUMC-SURV surgical resection dataset. Scores were dichotomized into high- and low-TIL groups using the method-specific median score.

\begin{figure}[!htbp]
    \centering
    \begin{subfigure}{0.48\columnwidth}
        \centering
        \includegraphics[width=\linewidth]{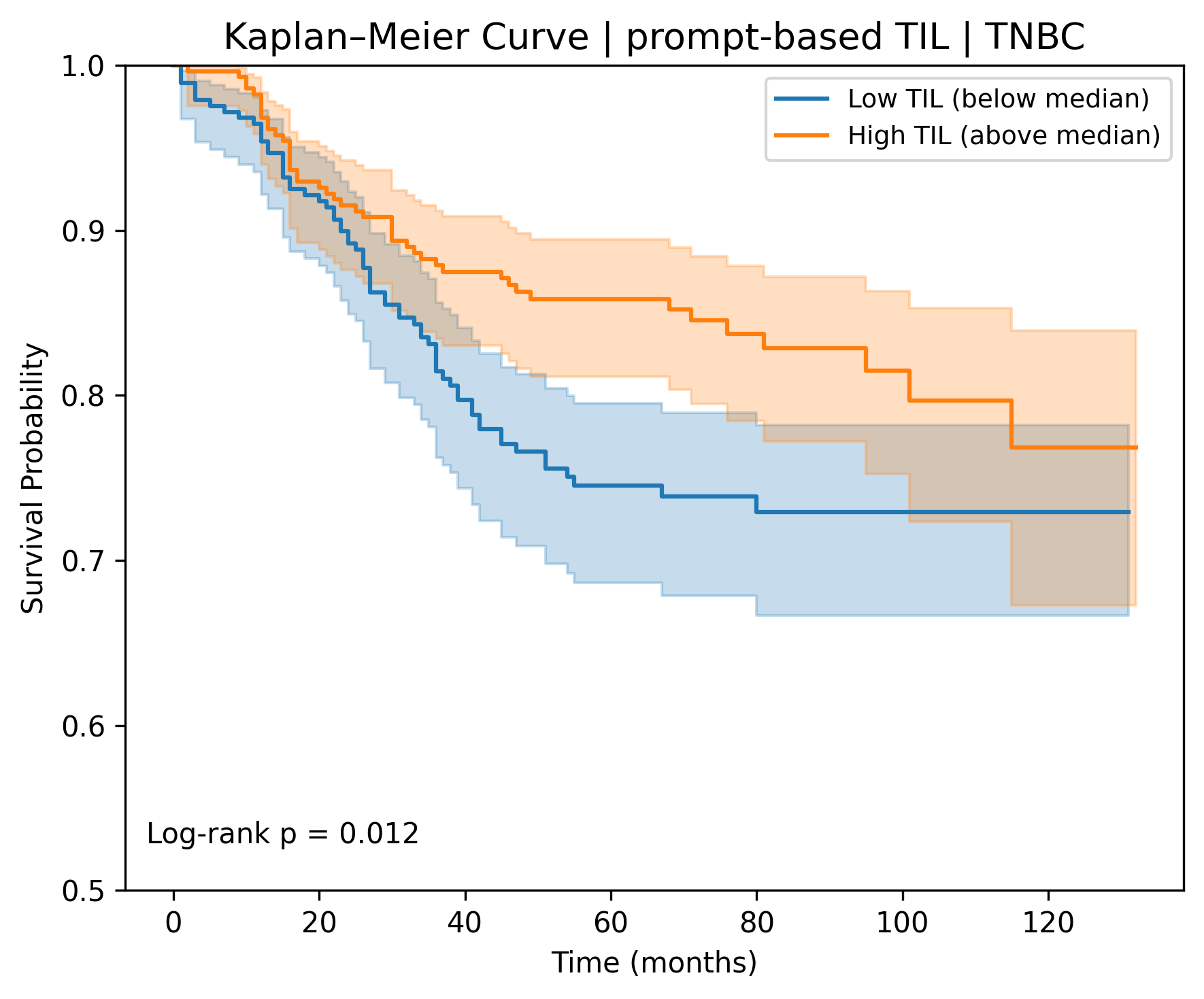}
        \caption{\textbf{TNBC surgical resections.}}
    \label{fig:kaplan_meier_curve_tnbc}
    \end{subfigure}
    \hfill
    \begin{subfigure}{0.48\columnwidth}
        \centering
        \includegraphics[width=\linewidth]{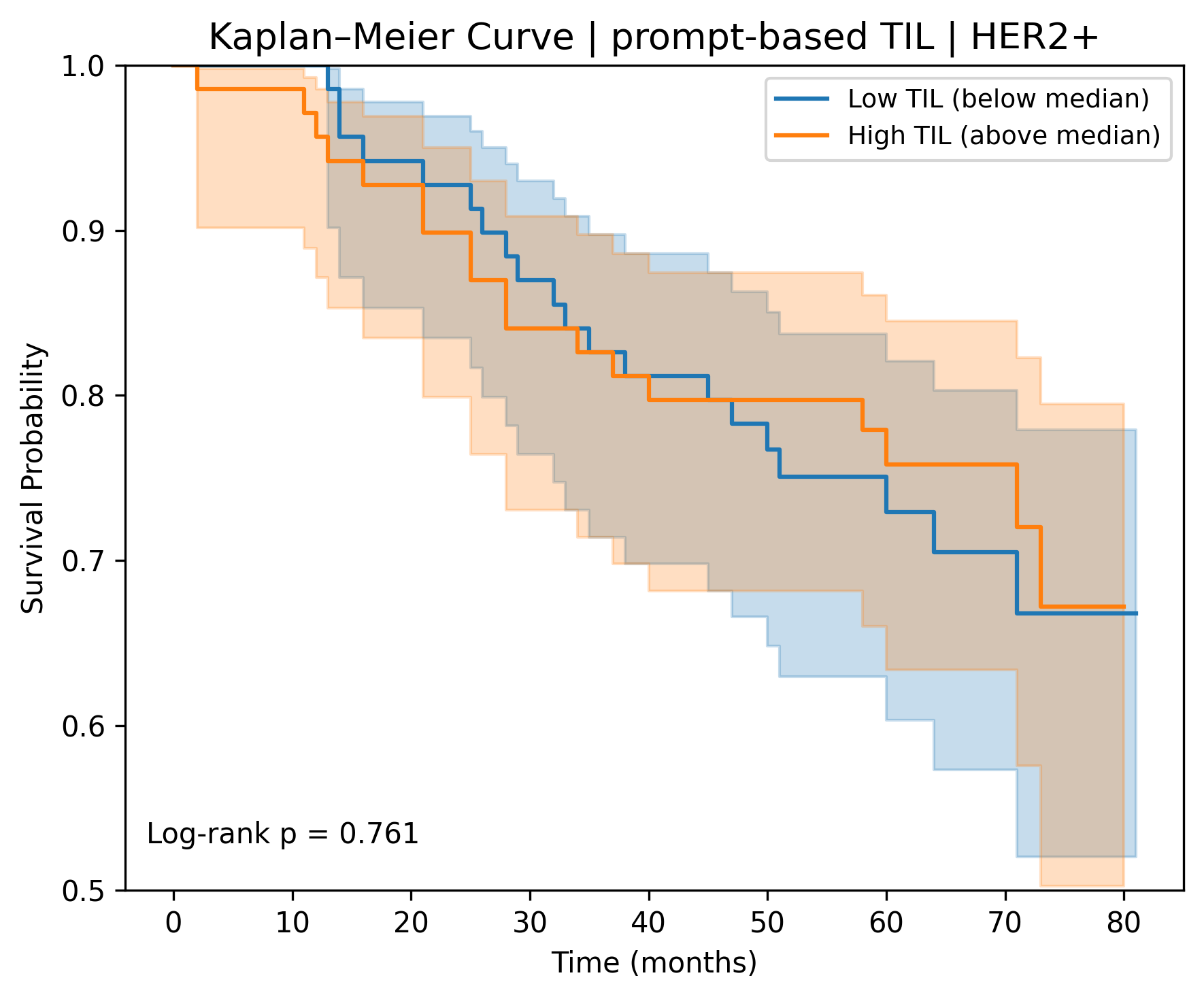}
        \caption{\textbf{HER2-positive surgical resections.}}
    \label{fig:kaplan_meier_curve_HER2-positive}
    \end{subfigure}
    \label{fig:kaplan_meier_curves}
    \caption{\textbf{Survival stratification by computational TIL scores.} Kaplan--Meier survival curves are shown for (a) 569 patients with
TNBC and (b) 138 patients with HER2-positive breast cancer. Computational TIL scores are dichotomized into high and low computational TIL groups using the method-specific median score.}
\end{figure}

Among 569 TNBC cases, Kaplan--Meier curves showed separation between the high- and low-TIL groups, with higher prompt-derived TIL scores associated with longer overall survival (\autoref{fig:kaplan_meier_curve_tnbc}). The difference between groups was statistically significant by log-rank testing (\(p = 0.012\)). Among the supervised reference methods, one method also showed significant separation (\(p = 0.022\)), whereas the remaining methods showed weaker log-rank \(p\)-values (0.061 and 0.093) (Figure S5).

In the 138 HER2-positive surgical resections, no statistically significant survival separation was observed for the prompt-derived score or the supervised reference methods (\autoref{fig:kaplan_meier_curve_HER2-positive} and Figure S4).

These analyses indicate that the prompt-derived score captured variation associated with overall survival in the TNBC resection cohort, whereas an association was not observed in the HER2-positive cohort.

\subsection*{Image--text similarity captures tissue and quantitative variation}
Finally, we investigated whether the image--text similarity signals underlying the slide-level score corresponded to the histological concepts described by the prompts.

\begin{figure*}[t]
    \centering
    \begin{subfigure}{0.49\textwidth}
        \centering
        \includegraphics[width=\textwidth]{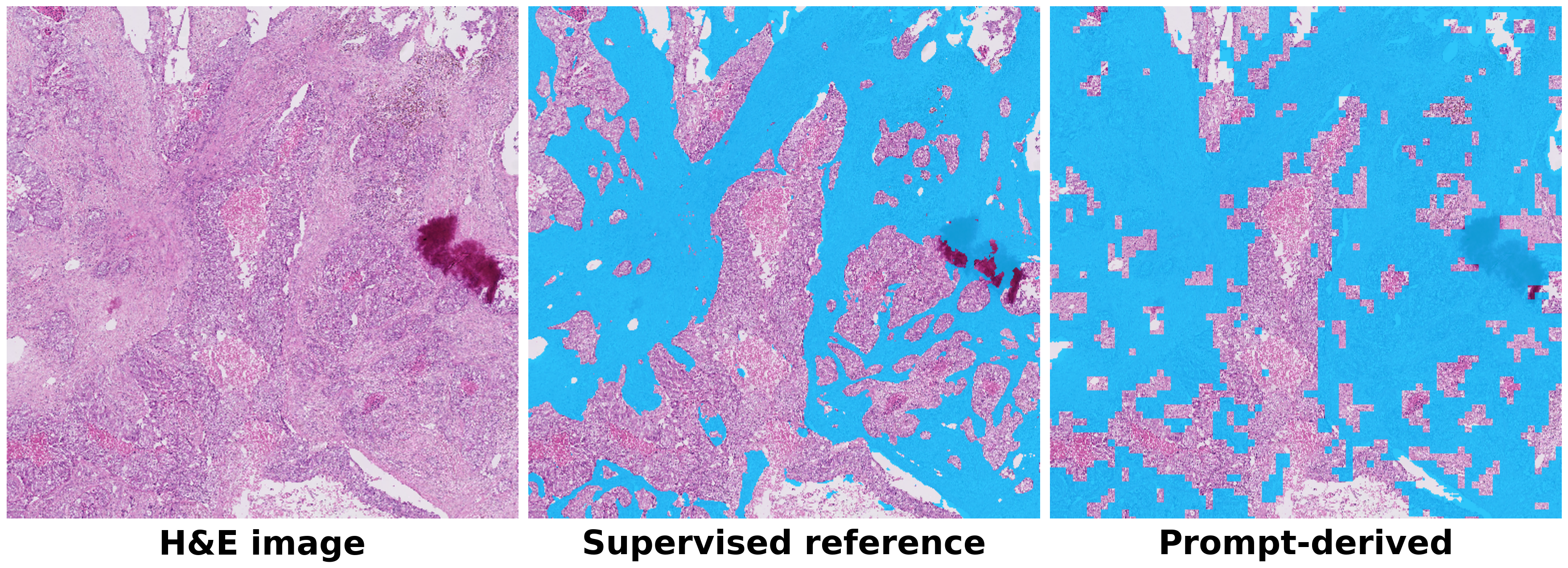}
        \caption{Resection: agreement.}
        \label{fig:visual_examples_roi_good}
    \end{subfigure}
    \hfill
    \begin{subfigure}{0.49\textwidth}
        \centering
        \includegraphics[width=\textwidth]{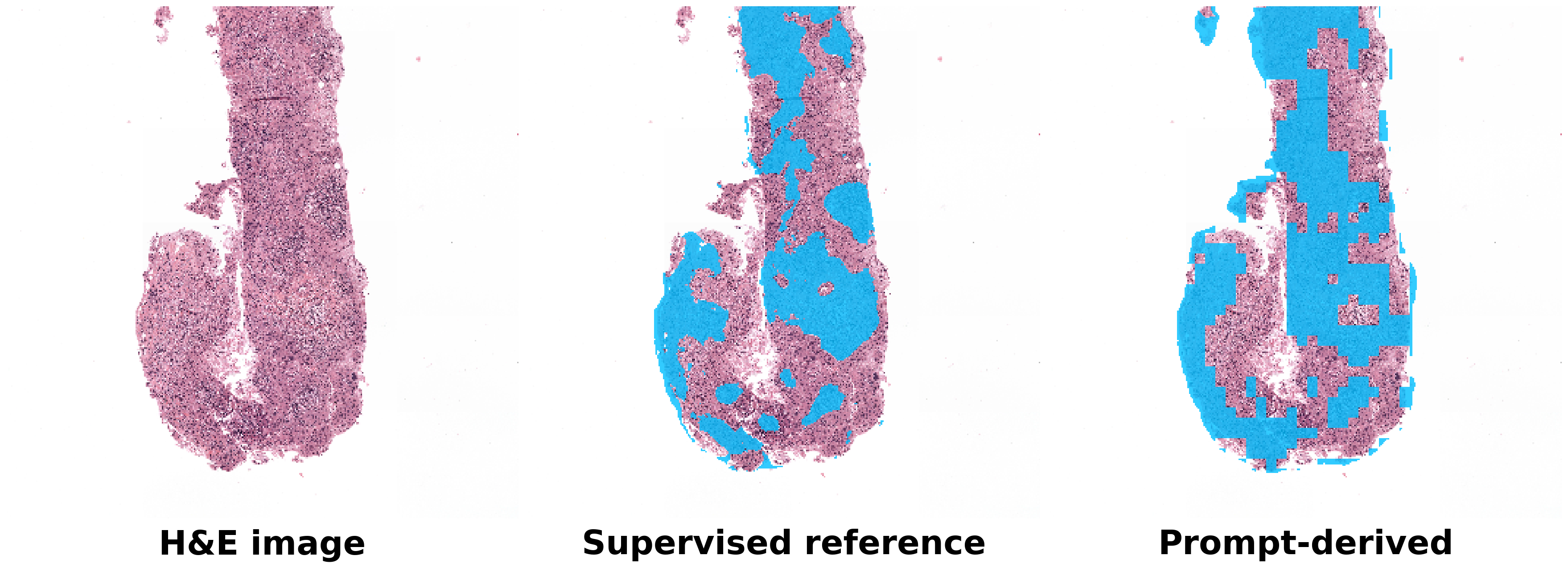}
        \caption{Biopsy: agreement.}
        \label{fig:visual_examples_biopsy_good}
    \end{subfigure}
    \vspace{0.5cm}
    \begin{subfigure}{0.49\textwidth}
        \centering
        \includegraphics[width=\textwidth]{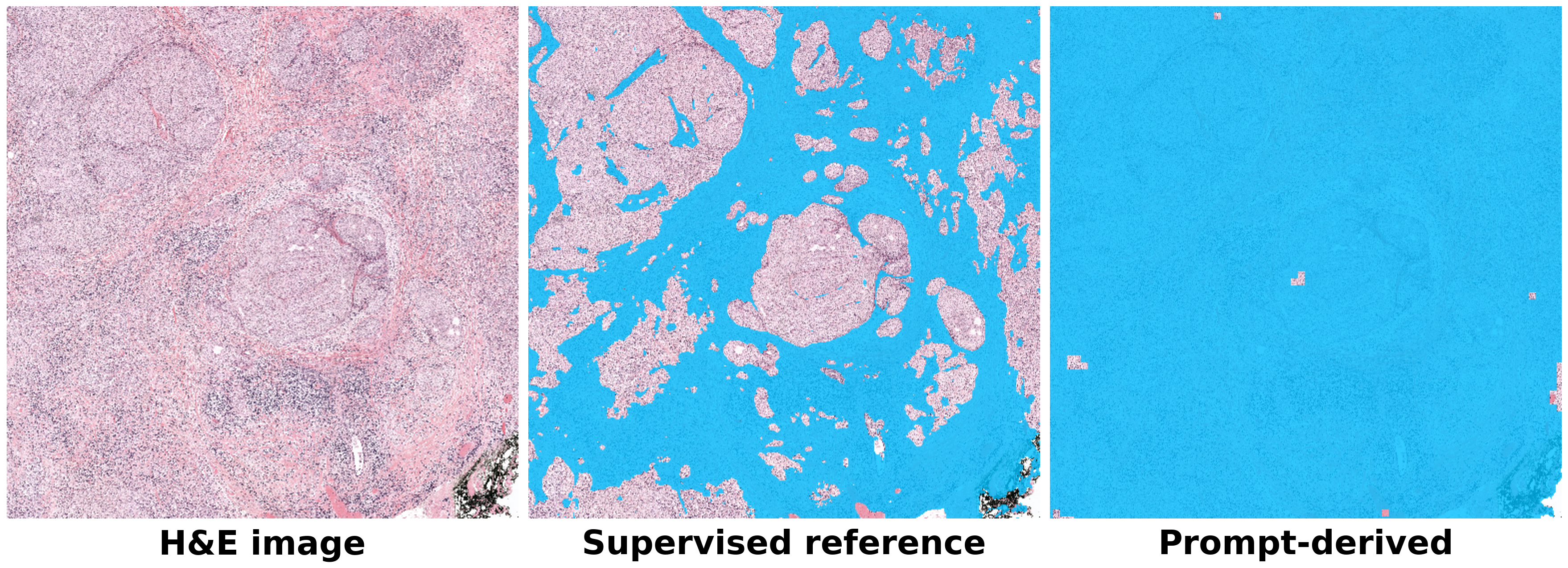}
        \caption{Resection: over-segmentation.}
        \label{fig:visual_examples_roi_bad}
    \end{subfigure}
    \hfill
    \begin{subfigure}{0.49\textwidth}
        \centering
        \includegraphics[width=\textwidth]{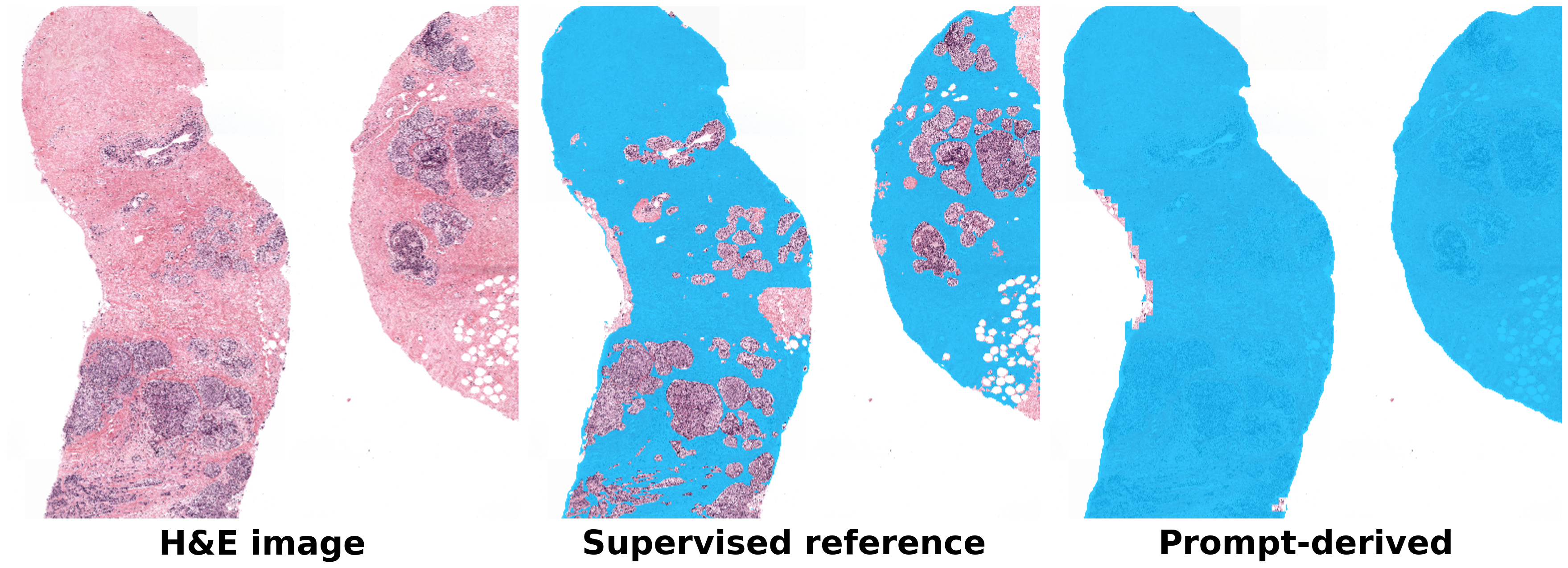}
        \caption{Biopsy: over-segmentation.}
        \label{fig:visual_examples_biopsy_bad}
    \end{subfigure}
    \caption{\textbf{Illustrative examples of tumor-associated stroma localization.} H\&E images (left) are compared with tumor-associated stroma masks generated by the supervised reference method biototem (middle) and the prompt-derived approach (right). Blue overlays indicate regions classified as tumor-associated stroma. In (a) and (b), both methods identify corresponding tumor-associated stromal regions in a resection specimen and a biopsy, respectively. In (c) and (d), the prompt-derived approach labels nearly all tissue as tumor-associated stroma, whereas the supervised reference method identifies a more restricted region.}
    \label{fig:visual_examples}
\end{figure*}

Visual inspection showed that thresholded tumor-associated stroma similarity maps could identify regions that overlapped with predictions from a supervised TIL method, although examples with limited agreement were also observed (\autoref{fig:visual_examples}). We next assessed tumor-associated stroma classification at the patch level using densely annotated tissue regions. Across VLMs and image resolutions, classification performance generally increased when a larger proportion of stromal tissue was required for a patch to be labeled positive (Figure S6), although performance varied between model--resolution combinations. Performance reported at 4.0 \textmu m/px was unstable and substantially fewer patches were available at this resolution (Table S3).

We assessed whether the variance in image--text similarity to lymphocyte-related prompts correlated with reference TIL scores in 81 reference images. For the 88 evaluated lymphocyte prompts, correlations differed substantially across models and prompts (Table S4). The maximum observed Pearson correlation was 0.707, obtained with PLIP, whereas the maximum Spearman correlation was 0.714, obtained with CONCH. For CONCH and PRISM, four of the five highest ranking prompts overlapped between the Pearson- and Spearman-based rankings.

\section{Discussion}
We developed and evaluated a framework that derives quantitative biomarker scores directly from image--text similarity generated by pretrained pathology VLMs, without fine-tuning the model or fitting a downstream predictor. 
Using TIL assessment in breast cancer, we combined a prompt-derived localization mask for tumor-associated stroma with a continuous lymphocyte-related similarity mask to obtain a slide-level score. 
A configuration selected using a small development dataset maintained its correlation with pathologist visual TIL assessment across external cohorts, performed within the range of three previously reported supervised methods, and showed associations with clinical outcomes.

The selected configuration showed moderate to strong correlations with pathologist visual TIL assessment across three independent biopsy datasets, within the range observed for the three evaluated supervised reference methods (biototem, cellsvision, and didsr), although their relative performance varied between cohorts.
These results support the aim of deriving a continuous TIL-related score from pretrained image--text representations without model fine-tuning or task-specific predictor training. 

Our findings complement recent work on label-efficient computational stromal TIL assessment (ECTIL) \cite{Schirris2025ECTIL}, which demonstrated that features from pretrained pathology models can support continuous TIL quantification through supervised regression and multicentre validation.
Whereas ECTIL trains a task-specific regression model on pretrained image features to predict slide-level TIL scores, our approach derives continuous scores directly from image--text similarity without training a downstream predictor. 
Both approaches corroborate the value of pretrained data representations, which may reduce the amount and granularity of task-specific annotation required for quantitative biomarker assessment.

We also evaluated whether the fixed prompt-derived scores captured variation associated with clinical outcomes, although neither pCR nor survival information was used during configuration selection.
Associations with pCR varied across cohorts and molecular subtypes, both in discriminatory performance and statistical significance.
Prompt-derived TIL scores showed statistically significant discrimination of pCR in three of the five evaluated cohorts.
Discrimination was modest in the NKI TNBC cohort, stronger in DIGITILS TNBC, and uncertain in the small SCDC TNBC cohort, while in the HER2-positive cohorts a significant association was observed in DIGITILS but not in the smaller SCDC cohort.
The relatively small cohort sizes, especially for SCDC TNBC with only 15 cases, limit statistical power and the precision of some findings.
The results suggest that the prompt-derived scores, which were configured to reflect visual TIL assessment, captured variation associated with treatment response, with associations broadly similar to those observed for visual TIL scores.

The survival findings are consistent with this interpretation. 
In 569 TNBC surgical resections, higher prompt-derived TIL scores were associated with longer overall survival when patients were stratified using each method's median score. 
No significant survival separation was observed in the 138 HER2-positive cases, which is consistent with previously reported analyses of supervised TIL scores on the RUMC-SURV TNBC dataset \cite{rijthoven_tiger_2026}, although this does not necessarily indicate an absence of association as the analysis relied on cohort-specific median dichotomization.
The pCR and survival analyses suggest that prompt-derived similarity scores capture variation associated with clinical endpoints with associations similar to those observed for visual and supervised computational TIL scoring.

The analysis of the image--text similarity maps provides insight into how the score relates to the targeted histological concepts.
Prompt-derived stromal regions overlapped with supervised tissue predictions in some examples but differed in others, and patch-level discrimination improved when positive patches contained a larger proportion of stroma, indicating that the prompt-driven localization was able to localize the prompted concept.
Similarly, the image--text similarity to lymphocyte-related prompts was positively associated with visual TIL scores in the reference-image set, supporting that representations contain information related to variation in lymphocyte density.
The variation across VLMs, image resolutions, and prompt formulations showed that a pretrained VLM does not automatically provide a task-specific quantitative score from an arbitrary prompt. Instead, the relationship between the image--text similarity and the quantitative score must be configured for the intended biomarker. Our framework does this by using a development dataset to systematically select and optimized configurations that best align the derived score with reference labels.

The optimization experiments, performed on the selected configuration, provided further insight into how prompt selection influences TIL quantification performance.
We found that the lymphocyte description had a greater influence on performance than the stromal description. This was expected because the lymphocyte similarity map provides the continuous values averaged into the slide-level score, whereas the binary stromal mask determines the tumor-associated stroma region to which those values are restricted. Changing the lymphocyte prompt changes the measured signal, while changing the stromal prompt changes the region to which it is measured.
For example the prompt ``there is a large number of mononuclear lymphoid cells'' performed better than prompts using broader terminology such as ``immune cells'' or ``white blood cells''.
This suggests that descriptions explicitly mentioning lymphocyte abundance and aligning more closely with the TIL assessment guidelines can better target relevant information in the pretrained representations. 
Prompt performance also depends on the image--text associations learned during VLM pretraining, which differs across models. Although knowledge of a models' pretraining data could inform prompts design to align with the learned associations, the relevant data are often inaccessible. By evaluating a broad range of prompt formulations against a development dataset, our framework reduces the need to rely on this prior knowledge.

Our work has some limitations. 
First, the selection of the VLM, image resolution, prompts, and similarity thresholds is data-driven and therefore depends on the quality and representativeness of the development dataset. 
In this work, a relatively small development dataset of 82 WSIs with high-quality expert-assigned visual TIL scores was sufficient to identify a configuration.
The external validation confirmed that the selected configuration maintained its association with visual TIL assessment, but not whether the same configuration would be selected using a different development dataset. 
Repeated selection across different development sets would help establish the stability of the selected configuration and the number and representativeness of reference annotations required.
Second, the prompt-derived score represents a continuous measure of image--text similarity rather than a calibrated percentage of stromal area occupied by lymphocytes. 
Although this limits direct interpretation on the visual TIL scale, it does not prevent comparison through correlation or the evaluation of the associations with clinical outcomes.

Although evaluated here for TIL assessment, the framework was designed as a general approach to continuous biomarker quantification, and the selected VLMs are not specific to breast cancer. 
By changing natural language prompts to histological concepts that are relevant for other biomarkers, and combining their similarity maps, the framework could be applied to other organs.
This could accelerate quantitative biomarker research by enabling the evaluation of multiple hypotheses involving different histological concepts and their interactions, using a limited set of slide-level reference annotations for configuration selection.
A related approach was recently demonstrated by SPARK \cite{Trost_spark}, which uses autonomous agents to generate and evaluate biologically motivated histological hypotheses. However, SPARK quantifies hypotheses using a set of predefined masks obtained from task-specific models. 
Our framework could expand such an approach with more flexible quantification by deriving localization and continuous similarity maps via natural language prompts. This allows hypotheses with candidate tissue concepts to be quantified without first developing a dedicated model for a new target tissue.

Future work is needed to evaluate the framework for other biomarkers. 
The current implementation was evaluated for a biomarker that can be represented by two concepts, a tumor-associated stroma mask and a lymphocyte density mask.
Their combination by multiplication reflects visual TIL assessment, but other biomarkers may require additional concepts or more complex relationships between them. 
Future work could focus on alternative similarity-map processing, mask combinations, aggregation strategies, and configuration objectives, providing further flexibility to the framework. 
For example, clinical outcomes could be used as a configuration target, allowing configurations to be optimized without requiring visual reference scores.

\section{Conclusion}
We demonstrate that pretrained pathology VLMs can be used to derive continuous TIL-related scores without model fine-tuning or downstream predictor training. 
The agreement with visual TIL assessment across independent cohorts and the observed associations with clinical outcomes suggest that pretrained image--text representations contain information relevant to quantitative assessment. 
The analyses of similarity maps and prompts indicate that the results depend on both the histological information represented by the model and their natural language formulation, showing that the VLM, image resolution, prompts, and thresholds must be selected against task-specific reference labels to obtain a relevant quantitative signal.
The framework offers the potential to investigate whether combinations of histological concepts can be used to quantify biomarkers, although applying this to other biomarkers remains to be evaluated.

\section{Code availability}
Code developed for this study will be made publicly available upon publication.
\section{Data availability}
The minimum dataset required to interpret and reproduce the analyses in this study consists of histopathology whole-slide images and corresponding annotations used in the TIGER challenge and external validation sets. 

\paragraph{TIGER public training data} are available via the AWS Open Data Registry \url{https://registry.opendata.aws/tiger/}, which hosts the full set of training whole-slide images and manual annotations for the TIGER WSIROIS stroma reference set (WSIROI) and TIGER WSITILS development dataset (WSITILS) subsets.

\paragraph{TILs WG reference-image set}
The reference image set used for sTIL assessment is publicly available through the International Immuno-Oncology Biomarker Working Group on Breast Cancer website (\url{https://www.tilsinbreastcancer.org/more_reference_images_and_pitfall_exercises/}). 

\paragraph{The RUMC-SURV surgical resection dataset} is not directly accessible to preserve the integrity of the TIGER benchmark, and is available via indirect (i.e., restricted) access by submitting algorithms for evaluation via the Grand Challenge platform \url{https://tiger.grand-challenge.org}. Access is limited to model evaluation; raw data are not downloadable. Joining the platform using a verified user account and submitting a model gives immediate indirect access to the data. Data are available for the duration of the platform’s operation for at least five years since the launch of the challenge. 

\paragraph{NKI, DIGITILS and SCDC datasets} consist of histopathology images and associated clinical outcome data. Access to these datasets is subject to ethical approval, patient consent, and institutional data-use agreements. Access to these datasets can be requested directly through the respective data-owning clinical trial groups or institutions. Requests for NKI should be directed to Esther Lips (e.lips@nki.nl). Requests for DIGITILS should be directed to Mieke van Bockstal (mieke.vanbockstal@saintluc.uclouvain.be). Requests for SCDC should be directed to Giuseppe Bogina (giuseppe.bogina@sacrocuore.it).
\section{Contributions}
M.S. designed and implemented the methodology, conducted all computational experiments and analyses, and wrote the manuscript.
F.M., a board-certified pathologist, curated the terminology of the concepts and the natural language prompts used in the framework.
E.M. and G.B. contributed to data curation and annotation for the SCDC dataset. 
M.B. contributed to data curation and annotation for the DIGITILS dataset. 
E.H.L. contributed to data curation and annotation for the NKI dataset. 
J.v.d.L. co-supervised the study and contributed to manuscript revision.
F.C. conceived and supervised the study, co-designed experiments, supervised the implementation and analyses, and contributed to manuscript revision.
All authors read and approved the final manuscript.
\section{Funding}
F.C., J.vd.L., and M.S. received funding from the Innovative Medicines Initiative 2 Joint Undertaking under grant agreement No 945358. This Joint Undertaking receives support from the European Union’s Horizon 2020 research and innovation program and EFPIA. \url{www.ihi.europe.eu}. The views expressed are those of the authors only, and neither the IMI JU nor the Commission is liable for any use that may be made of the information contained therein.
\section{Ethics}
Patients gave written informed consent, opted in, or did not opt-out (according to local clinical regulations) for the use of tissue for research purposes, which was approved by the ethical committees for all clinical cohorts and clinical trials. 
For DIGITILS, the institutional ethics committee approved this study (file number: RETRO-TNBC-15-2019/03JUL/297 for the TNBC cohort, file name: RETRO-HER2-15 for the HER2-positive cohort). The use of the slides from SCDC for the study was approved by the Ethics Committee for Clinical Research of the Provinces of Verona and Rovigo under number 25046. The use of the slides from NKI for the study was approved by the institutional review board of the Netherlands Cancer Institute under number CFMPB737.

\bibliographystyle{unsrtnat}
\bibliography{references}

\newpage
\clearpage
\onecolumn

\appendix
\renewcommand{\thetable}{S\arabic{table}} 
\renewcommand{\thefigure}{S\arabic{figure}} 
\renewcommand{\thelstlisting}{Supplementary \arabic{lstlisting}} 
\setcounter{table}{0}
\setcounter{figure}{0}
\setcounter{lstlisting}{0}

\section{Supplementary Appendix}
\subsection{Supplementary Figures}
\begin{figure}[!htbp]
    \centering
    \includegraphics[width=\textwidth, height=0.5\textheight, keepaspectratio]{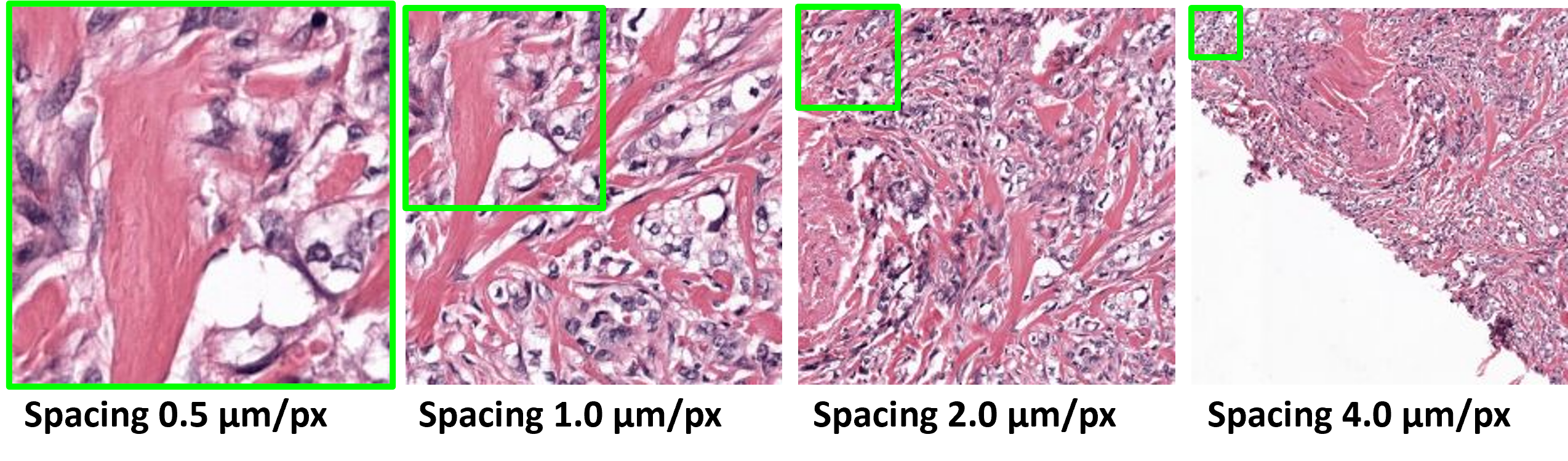}
    \caption{\textbf{Illustration of resolution-dependent context in image patches.} $224 \times 224$ pixel image patches are shown at 0.5, 1.0, 2.0, and 4.0 \textmu m/px. The highlighted region in the 0.5 \textmu m/px patch is shown by the green box within progressively larger tissue contexts at lower resolutions. Each panel has the same pixel dimensions but covers an increasing physical tissue area, trading fine cellular detail for broader architectural context.}
    \label{sup_fig:resolutions}
\end{figure}

\begin{figure}[!htbp]
    \centering
    \includegraphics[width=\textwidth, keepaspectratio]{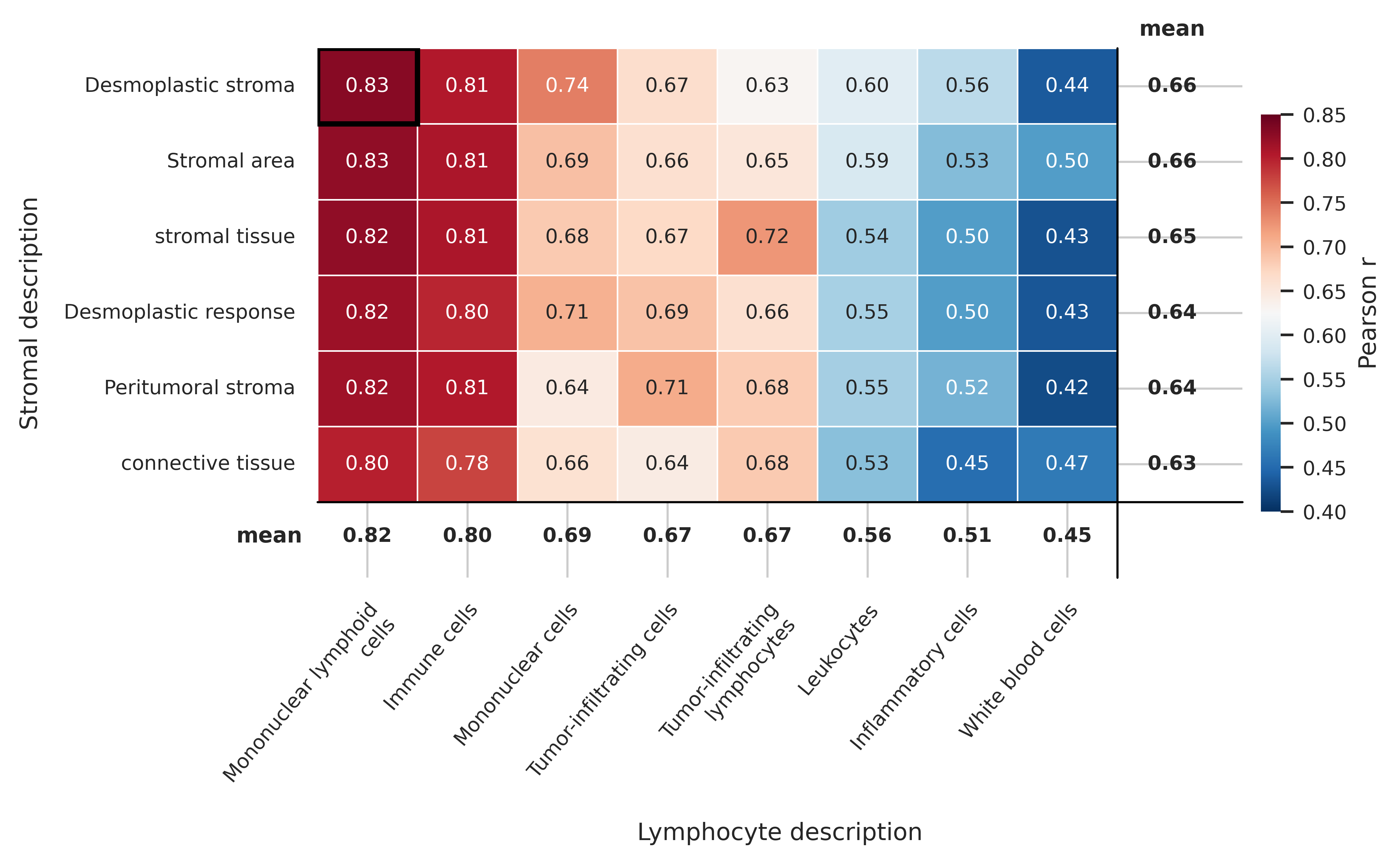}
    \caption{\textbf{Influence of stromal and lymphocyte descriptions on prompt-derived TIL performance.} 
    Heatmap showing the maximum Pearson correlation with visual TIL scores on the development dataset for each combination of stromal and lymphocyte target descriptions using the selected configuration. For each description pair, performance was maximized across the corresponding sentence-template and similarity-threshold combinations. Marginal values indicate mean performance for each description across combinations.}
    \label{sup_fig:synonym_evalution}
\end{figure}

\begin{figure}[!htbp]
    \centering
    \includegraphics[width=\textwidth, keepaspectratio]{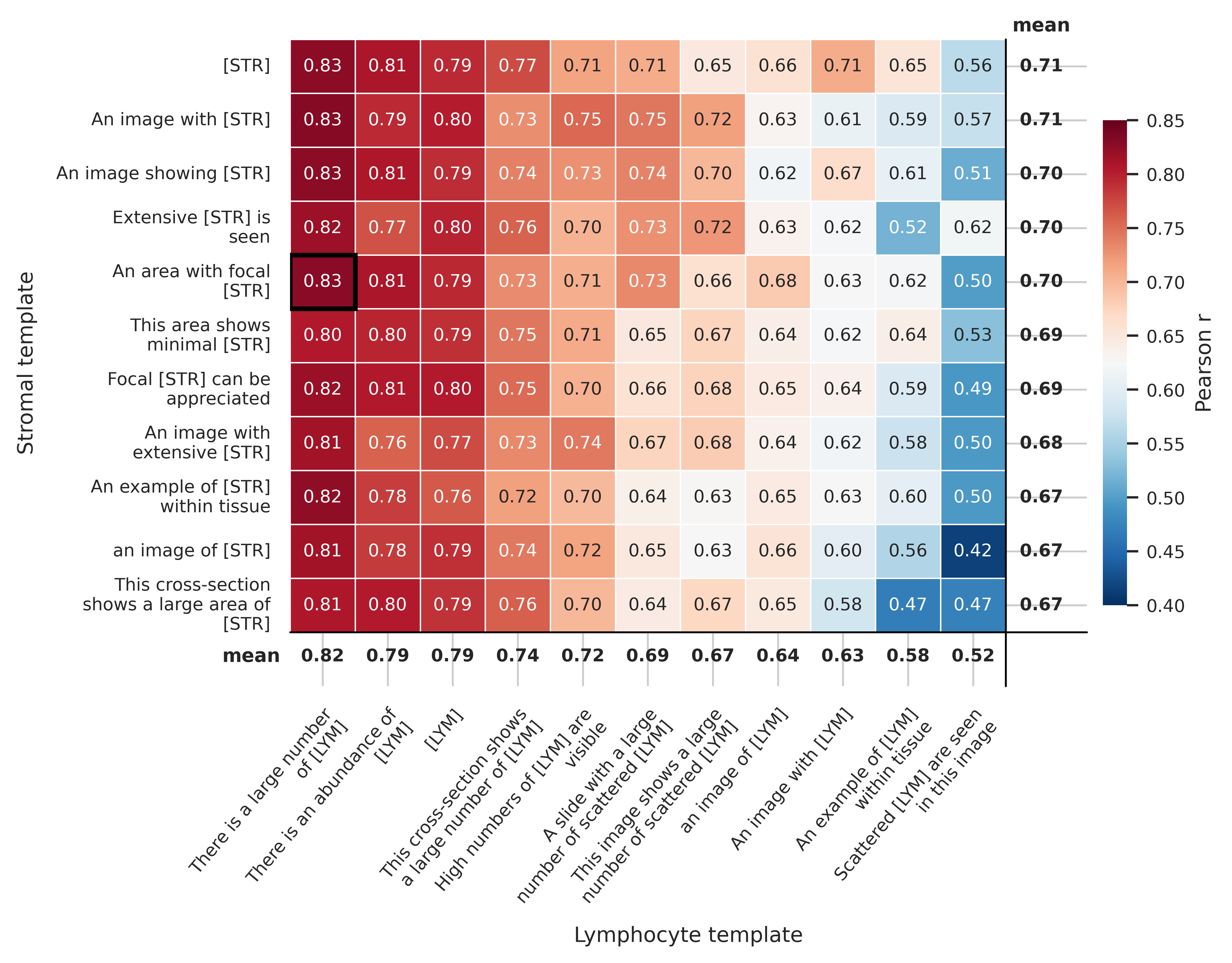}
    \caption{\textbf{Influence of stromal and lymphocyte sentence templates on prompt-derived TIL performance.} 
    Heatmap showing the maximum Pearson correlation with visual TIL scores on the development dataset for each combination of stromal and lymphocyte sentence templates using the selected configuration. For each template pair, performance was maximized across the corresponding stromal and lymphocyte target descriptions and similarity-threshold combinations. Marginal values indicate the mean performance for each template across combinations. [STR] and [LYM] indicate the positions of the stromal and lymphocyte descriptions within the corresponding sentence templates.}
    \label{sup_fig:sentence_evalution}
\end{figure}

\begin{figure}[!htbp]
    \centering
    \includegraphics[height=0.4\textheight, keepaspectratio]{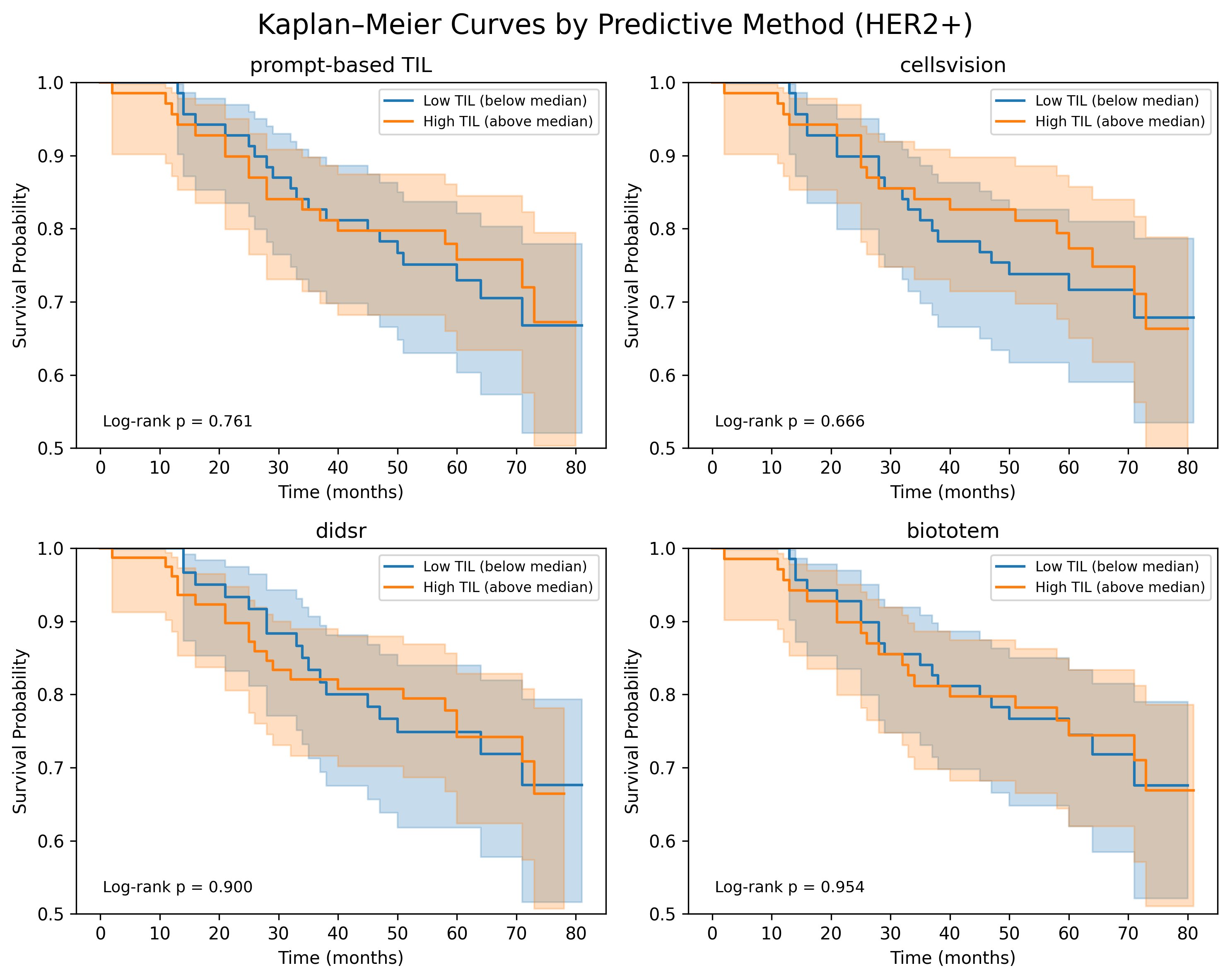}
    \caption{\textbf{Survival stratification by computational TIL scores in HER2-positive breast cancer surgical resections.} Kaplan--Meier survival curves are shown for 138 patients with HER2-positive breast cancer stratified into high and low computational TIL groups using the method-specific median score.}
    \label{sup_fig:kaplan_meier_curves_HER2-positive}
\end{figure}

\begin{figure}[!htbp]
    \centering
    \includegraphics[height=0.4\textheight, keepaspectratio]{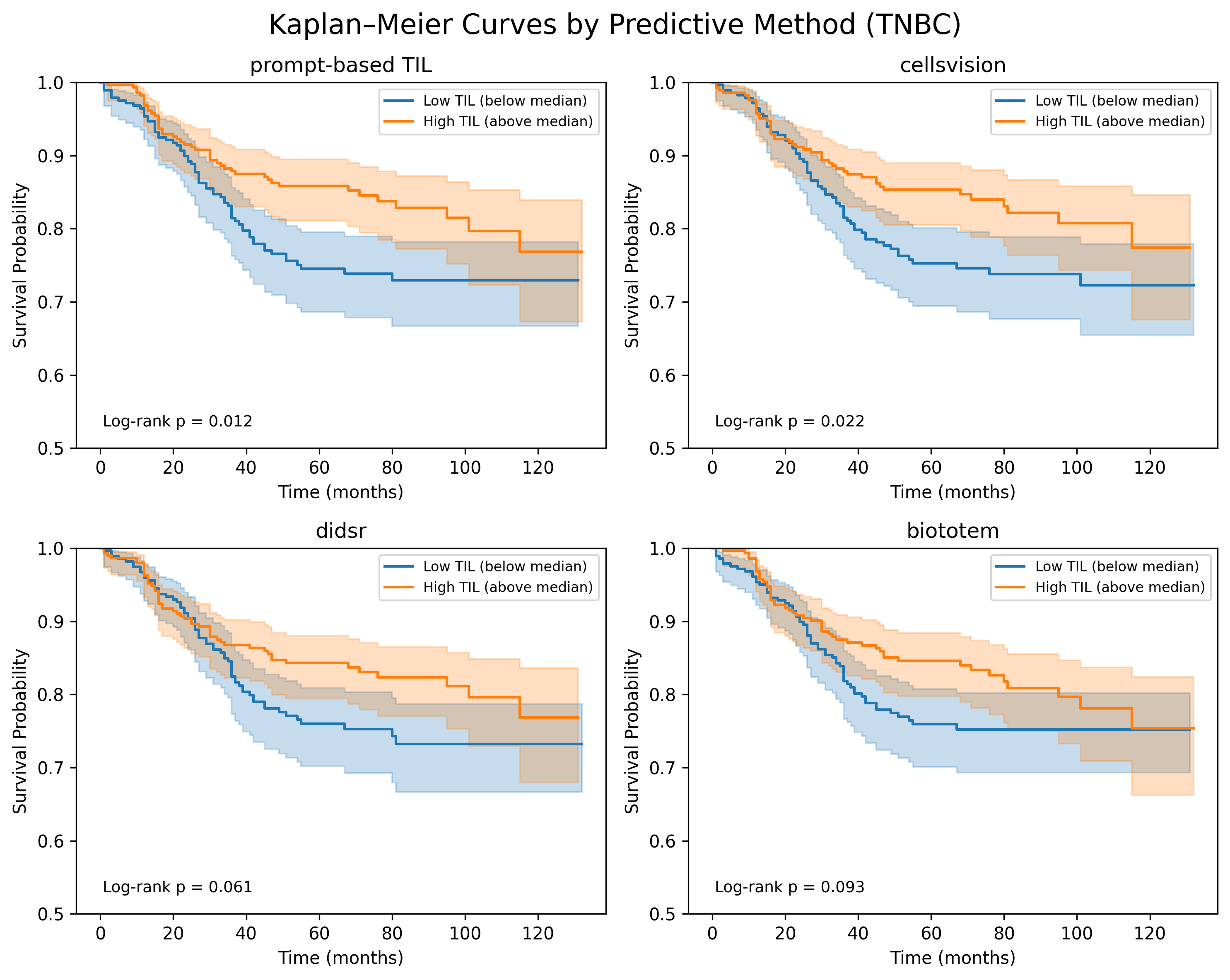}
    \caption{\textbf{Survival stratification by computational TIL scores in TNBC surgical resections.} Kaplan--Meier survival curves are shown for 569 patients with TNBC. Computational TIL scores are dichotomized into high and low computational TIL groups using the method-specific median score.}
    \label{supfig:kaplan_meier_curves_tnbc}
\end{figure}

\begin{figure}[!htbp]
    \centering
    \includegraphics[width=\textwidth, keepaspectratio]{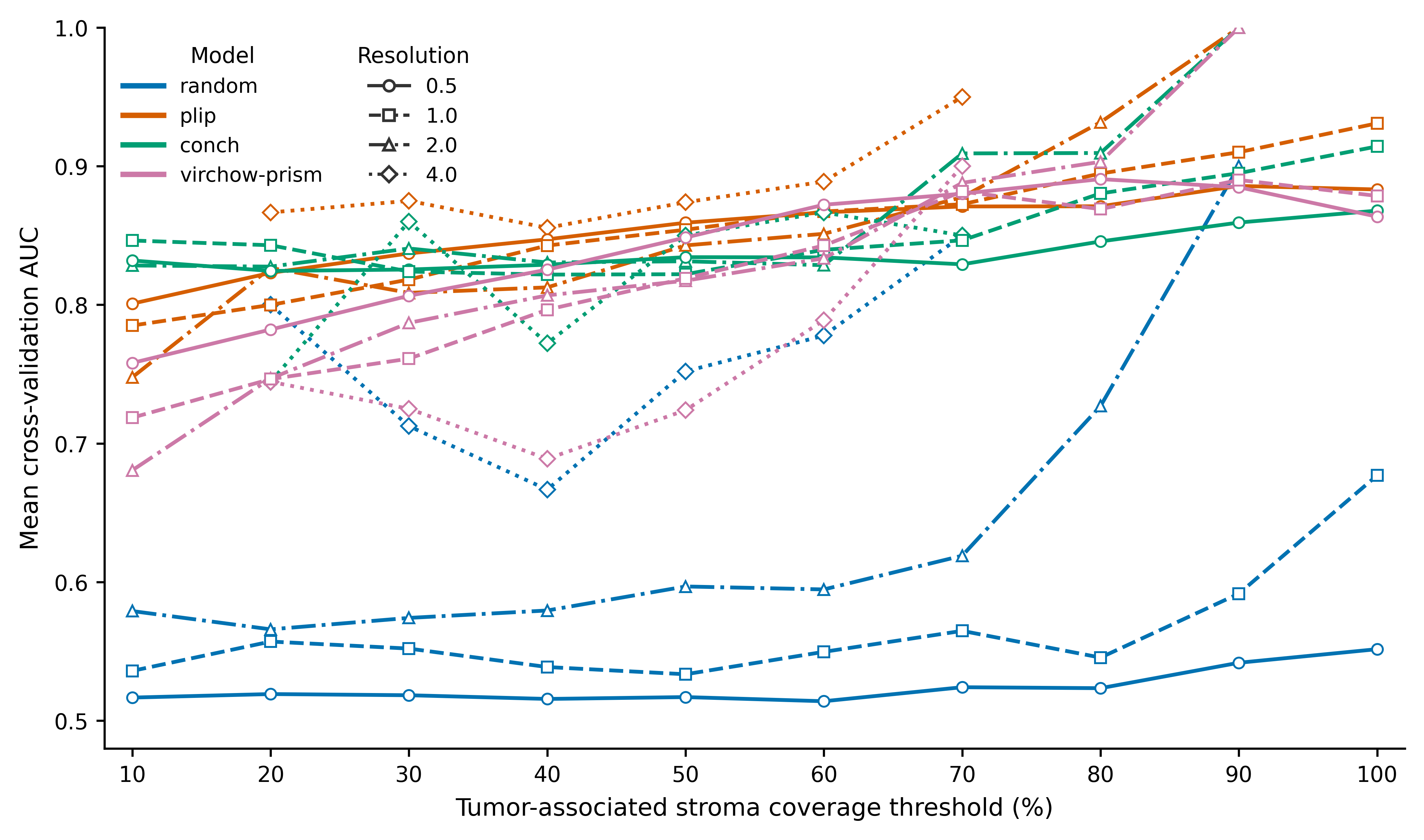}
    \caption{\textbf{Patch-level identification of tumor-associated stroma using prompt-derived cosine similarity.} Classification performance is shown across vision-language models, image resolutions, and tumor-associated stroma coverage thresholds used to define positive patches. For each model, resolution, and coverage threshold, AUC was calculated for each candidate stromal prompt using stratified five-fold cross-validation and averaged across folds. The maximum mean cross-validation AUC across candidate prompts is shown.}
    \label{sup_fig:lineplot_patch_proportion}
\end{figure}
\clearpage
\subsection{Supplementary Tables}
\begin{table}[!ht]
\centering
\caption{\textbf{Overview of candidate pathology and biomedical vision-language foundation models considered.} Models are summarized by pretraining data, image input size, feature dimensionality, image-text alignment strategy, and model availability. Inclusion required pathology specific training, accessible pretrained weights and aligned image and text representations for computing patch-level cosine similarity.}
\label{sup_tab:overview_vlfm}
\footnotesize
\renewcommand{\arraystretch}{1.25}
\setlength{\tabcolsep}{4pt}
\begin{tabularx}{\textwidth}{
    @{}
    >{\raggedright\arraybackslash}p{1.65cm}
    >{\raggedright\arraybackslash}X
    >{\centering\arraybackslash}p{1.3cm}
    >{\centering\arraybackslash}p{1.5cm}
    >{\raggedright\arraybackslash}X
    >{\raggedright\arraybackslash}p{1.5cm}
    >{\raggedright\arraybackslash}p{1.8cm}
    @{}
}
\toprule
    \textbf{Model} 
  & \textbf{Training data} 
  & \textbf{Vision Input} 
  & \textbf{Feature Size} 
  & \textbf{Exclusion criteria} 
  & \textbf{Image--text alignment} 
  & \textbf{Availability} \\ 
  \midrule
  
  PLIP \textsuperscript{\cite{huang2023plip}} & 208,414 pathology image--text pairs (OpenPath; CLIP initialization) & \(224 \times 224\) & 512 & Included & Contrastive & Open-source \\
  
  CONCH \textsuperscript{\cite{lu2024aconch}} & 1.17M histopathology image--caption pairs & \(224 \times 224\) & 512 & Included & contrastive + captioning & open-source \\
  
  PRISM \textsuperscript{\cite{shaikovski2024prism}} & 587,196 WSIs with 195,344 associated reports & \(224 \times 224\) & 1,280 & No direct patch-level image--text alignment & Slide-level contrastive + report generation & open-source \\
  
  BioMedCLIP \textsuperscript{\cite{zhang2024biomedclip}} & 15.28M biomedical image--caption pairs (PMC-15M) & \(336 \times 336\) & 512 & Broad biomedical pretraining & Contrastive & Open-source \\
  
  QuiltNet (Quilt-1M) \textsuperscript{\cite{ikezogwo2023quilt}} & Quilt-1M image--text pairs & \(224 \times 224\) & 512 & Not included in the evaluated model set & Contrastive & Open-source \\
  
  Prov-GigaPath \textsuperscript{\cite{xu2024gigapath}} & 1.3B tiles from 171,189 WSIs & \(256 \times 256\) & 1,024 & No patch-level image-text alignment & Contrastive & Open-weight \\
  
  PathChat \cite{Lu2024} & 456,000 image--text instructions consisting of 999,202 question--answer turns & \(256 \times 256\) & N/A (generative model) & No patch-level image-text alignment & generative captions + contrastive & proprietary \\
  
  GPFM \textsuperscript{\cite{Ma2026}} & 190 million tiles from 72,280 WSIs & \(512 \times 512\) & 512 & Only pathology data & Contrastive & closed \\
 
  PathCLIP \textsuperscript{\cite{Zheng2025}} & over 200,000 image--text pairs &  \(224 \times 224\) & 512 & Model not available & Contrastive & closed \\
  
  PathAsst \textsuperscript{\cite{Sun2023}} & over 207K pathology image--text pairs  &  & not reported & Model not available & generative architecture & closed \\
  \bottomrule
\end{tabularx}
\end{table}

\begin{table}[!ht]
\caption{\textbf{Prompt and threshold optimization for TIL quantification across models and resolutions.} Spearman (S) and Pearson (P) correlations are reported for the stromal and lymphocyte prompt combination achieving the highest Pearson correlation for each model and image resolution. Reported values correspond to the optimal Pearson-based configuration and may differ from those maximizing Spearman correlation.}
\centering
\renewcommand{\arraystretch}{1.2}
\setlength{\tabcolsep}{8pt}
\begin{tabular}{l c c c p{6.5cm}}
\toprule
\textbf{Method} & \textbf{Resolution} & \textbf{S} & \textbf{P} & \textbf{Prompts} \\
\midrule
\multirow{8}{*}{CONCH}
 & 0.5 \textmu m/px & \textbf{0.847} & 0.830 &
 {\small \raggedright ``An area with focal desmoplastic stroma'' \& ``There is a large number of mononuclear lymphoid cells''} \\
 & 1.0 \textmu m/px & 0.832 & \textbf{0.837} &
 {\small \raggedright ``Desmoplastic stroma'' \& ``Immune cells''} \\
 & 2.0 \textmu m/px & 0.820 & 0.828 &
 {\small \raggedright ``This cross-section shows a large area of connective tissue'' \& ``Immune cells''} \\
 & 4.0 \textmu m/px & 0.745 & 0.751 &
 {\small \raggedright ``Peritumoral stroma'' \& ``There is a large number of immune cells''} \\
\midrule
\multirow{11}{*}{PLIP}
 & 0.5 \textmu m/px & 0.595 & 0.563 &
 {\small \raggedright ``Extensive stromal area is seen'' \& ``There is a large number of immune cells''} \\
 & 1.0 \textmu m/px & 0.578 & 0.626 &
 {\small \raggedright ``Extensive desmoplastic response is seen'' \& ``Scattered mononuclear lymphoid cells are seen in this image''} \\
 & 2.0 \textmu m/px & 0.688 & 0.683 &
 {\small \raggedright ``Extensive desmoplastic response is seen'' \& ``High numbers of mononuclear cells are visible''} \\
 & 4.0 \textmu m/px & 0.564 & 0.614 &
 {\small \raggedright ``Extensive desmoplastic response is seen'' \& ``High numbers of mononuclear cells are visible''} \\
\bottomrule
\end{tabular}
\label{sup:wsitils_optimization_performance}
\end{table}

\begin{table}[!ht]
\caption{\textbf{Distribution of extracted patches across tissue classes and resolutions.} Values indicate the number of non-overlapping $224 \times 224$ patches containing each tissue class. As individual patches may contain multiple tissue classes, patches are counted independently for each class, and class-specific counts do not sum to the total number of unique patches. Values in parentheses indicate mean pixel-wise class coverage (\%) $\pm$ standard deviation, representing the proportion of pixels within each patch assigned to the corresponding class.}
\label{sup_tab:roi_extraction}
\centering
\begin{tabular}{p{2.8cm}llll}
\toprule
Class & 0.5 \textmu m/px & 1.0 \textmu m/px & 2.0 \textmu m/px & 4.0 \textmu m/px \\
\midrule
invasive tumor & 6,712 (36.9 $\pm$ 39.1) & 1,525 (37.4 $\pm$ 35.1) & 362 (37.4 $\pm$ 30.9) & 54 (33.7 $\pm$ 26.9) \\
tumor-associated stroma & 8,220 (36.3 $\pm$ 34.8) & 1,818 (36.2 $\pm$ 30.4) & 407 (36.5 $\pm$ 25.9) & 61 (41.5 $\pm$ 21.9) \\
in situ tumor & 697 (4.2 $\pm$ 18.6) & 185 (4.4 $\pm$ 17.6) & 58 (4.7 $\pm$ 15.4) & 11 (4.5 $\pm$ 12.6) \\
healthy glands & 70 (0.1 $\pm$ 1.4) & 31 (0.1 $\pm$ 0.9) & 15 (0.1 $\pm$ 0.7) & 2 (0.1 $\pm$ 0.4) \\
non-in situ necrosis & 1,253 (6.1 $\pm$ 21.0) & 357 (5.8 $\pm$ 18.0) & 115 (5.6 $\pm$ 15.3) & 21 (4.0 $\pm$ 8.6) \\
inflamed stroma & 3,436 (12.4 $\pm$ 25.3) & 892 (12.3 $\pm$ 22.3) & 245 (11.1 $\pm$ 17.5) & 46 (13.0 $\pm$ 14.9) \\
rest & 1,604 (3.1 $\pm$ 12.6) & 484 (3.0 $\pm$ 10.9) & 130 (3.1 $\pm$ 10.4) & 28 (1.7 $\pm$ 2.6) \\
\hline
Number of unique patches & 10,910 & 2,113 & 442 & 62 \\
\bottomrule
\end{tabular}
\end{table}

\begin{table}[!ht]
\centering
\caption{\textbf{Prompt variability for lymphocyte-density estimation across vision-language models.}
Spearman (S) and Pearson (P) correlations are shown for lymphocyte-related text prompts using image--text cosine similarity as a proxy for lymphocyte density. Mean values are computed over the top-five prompts ranked independently by each metric. "Overlap`` indicates the number of prompts shared between Pearson-ranked and Spearman-ranked top-five prompt sets.}
\label{sup_tab:prompt_variability_lymphocyte_density}
\renewcommand{\arraystretch}{1.25}
\setlength{\tabcolsep}{7pt}
\begin{tabular}{l l l l}
\toprule
\textbf{Model} & \textbf{Avg/Max P} & \textbf{Avg/Max S} & \textbf{Overlap} \\
\midrule
CONCH
& 0.594 / 0.608 & \textbf{0.690} / \textbf{0.714} & \textbf{4 / 5} \\
PLIP
& \textbf{0.673} / \textbf{0.707} & 0.585 / 0.604 & 2 / 5 \\
PRISM
& 0.283 / 0.305 & 0.317 / 0.373 & \textbf{4 / 5} \\
\bottomrule
\end{tabular}
\end{table}
\clearpage
\subsection{Supplementary Content}
\begin{lstlisting}[language=json, label={lst:prompt_design_json}, caption={Prompt templates for stroma and lymphocyte quantification. Class-specific descriptions (classnames) and reusable sentence templates (templates) to generate text prompts for model inference. STR denotes stromal prompts and LYM denotes lymphocyte prompts.}]
{
    "STR": {
        "classnames": [
            "connective tissue", 
            "Desmoplastic response",
            "Desmoplastic stroma",
            "Peritumoral stroma",
            "Stromal area",
            "stromal tissue",
            ],

        "templates": [
            "CLASSNAME",
            "an image of CLASSNAME",
            "An image with CLASSNAME",
            "An image showing CLASSNAME",
            "Extensive CLASSNAME is seen",
            "An area with focal CLASSNAME",
            "An image with extensive CLASSNAME",
            "This area shows minimal CLASSNAME",
            "Focal CLASSNAME can be appreciated", 
            "An example of CLASSNAME within tissue",
            "This cross-section shows a large area of CLASSNAME",
        ]
    },

    "LYM": {
        "classnames": [
            "Immune cells",
            "Inflammatory cells",
            "Leukocytes",
            "Mononuclear cells",
            "Mononuclear lymphoid cells",
            "Tumor-infiltrating cells",
            "Tumor-infiltrating lymphocytes",
            "White blood cells",
            ],
                
        "templates": [
            "CLASSNAME",
            "an image of CLASSNAME",
            "An image with CLASSNAME",
            "There is an abundance of CLASSNAME",
            "There is a large number of CLASSNAME",
            "High numbers of CLASSNAME are visible",
            "An example of CLASSNAME within tissue", 
            "Scattered CLASSNAME are seen in this image",
            "A slide with a large number of scattered CLASSNAME",
            "This cross-section shows a large number of CLASSNAME",
            "This image shows a large number of scattered CLASSNAME",
    }
}
\end{lstlisting}

\end{document}